\documentclass[10pt,twocolumn,letterpaper]{article}

\usepackage[pagenumbers]{cvpr} 

\usepackage{tikz}
\usetikzlibrary{arrows.meta,positioning,fit,calc}
\usepackage{microtype}
\usepackage{array}
\usepackage{colortbl}
\usepackage{tabularx}
\usepackage{algorithm}
\usepackage{algpseudocode}
\newcommand{\method}{RAVO\xspace}
\newcommand{\sg}{\operatorname{sg}}
\newcommand{\JSD}{\operatorname{JSD}}
\newcommand{\ind}{\mathbf{1}}
\newcommand{\missing}{\textemdash}
\definecolor{ravoblue}{RGB}{45,92,145}
\definecolor{ravogreen}{RGB}{23,202,46}
\definecolor{ravoorange}{RGB}{173,106,43}
\definecolor{ravogray}{RGB}{94,102,113}
\definecolor{cvprblue}{rgb}{0.21,0.49,0.74}
\usepackage[pagebackref,breaklinks,colorlinks,allcolors=cvprblue]{hyperref}

\def\confName{CVPR}
\def\confYear{2027}

\title{RAVO: Reliability-Aware Visual On-Policy Distillation}

\author{Weiye Zhu\textsuperscript{1}\footnotemark[1] \quad
Weifu Fu\textsuperscript{2} \quad
Zekai Zhang\textsuperscript{1} \quad
Yong Liu\textsuperscript{2} \quad
Feng Zheng\textsuperscript{1,3}\footnotemark[2]\\
{\tt\small
        \textsuperscript{1}SUSTech
        \textsuperscript{2}Tencent
        \textsuperscript{3}SpatialTemporal AI
}\\
}

\begin{document}

\maketitle
\footnotetext[1]{Work done during internship at Tencent} 
\footnotetext[2]{Corresponding author}

\begin{abstract}
Visual on-policy distillation transfers fine-grained perceptual knowledge from a teacher with privileged regional evidence to a student that observes the full image. However, visual privilege does not guarantee effective teacher guidance for every question. The teacher's visual input advantage over the student may not translate into effective distillation guidance, and confidently incorrect predictions can induce strong but misleading updates. Thus we propose \method, Reliability-Aware Visual On-Policy Distillation, a framework that strengthens privileged teachers and regulates the transfer of their guidance. 
\method independently verifies positive and negative teacher responses under privileged and corrupted visual inputs, along with student responses under full-image input. Verified rewards reinforce the positive teacher’s exploitation of regional evidence, while the three empirical success rates guide reliability-aware gating. Adaptive weighting scales accepted distillation according to positive-teacher success and adjusts student RLVR according to student success. Teacher guidance is transferred through distribution alignment on student-generated prefixes, while student RLVR provides task feedback independently of gate admission.
Experiments demonstrate the effectiveness of \method, with improved aggregate performance over the visual distillation baselines. 
Code is available at \href{https://github.com/waynechu1021/RAVO}{https://github.com/waynechu1021/RAVO}. 
\end{abstract}    
\section{Introduction}
\label{sec:intro}

Multimodal large language models (MLLMs)~\cite{internvl3,qwen2_5,bai2025qwen3,qwen35blog,gemini31pro,gpt54} have shown considerable potential in visual understanding and reasoning, and post-training can further strengthen these capabilities. Beyond supervised fine-tuning (SFT), reinforcement learning with verifiable rewards (RLVR)~\cite{shao2024deepseekmath,guo2025deepseek,liu2026dapo} has become an important paradigm for improving MLLM reasoning. It optimizes the model using verifiable rewards on the student's own generated responses~\cite{shao2024deepseekmath}. However, rewards based on final-answer correctness provide only sparse sequence-level feedback and do not directly identify which tokens need correction or how they should be corrected during generation. Providing more informative and reliable supervision at the generation states the student actually visits is therefore an important challenge in multimodal post-training.

\begin{figure}[t]
  \centering
  \begin{subfigure}{0.95\linewidth}
        \centering
        \includegraphics[width=\linewidth]{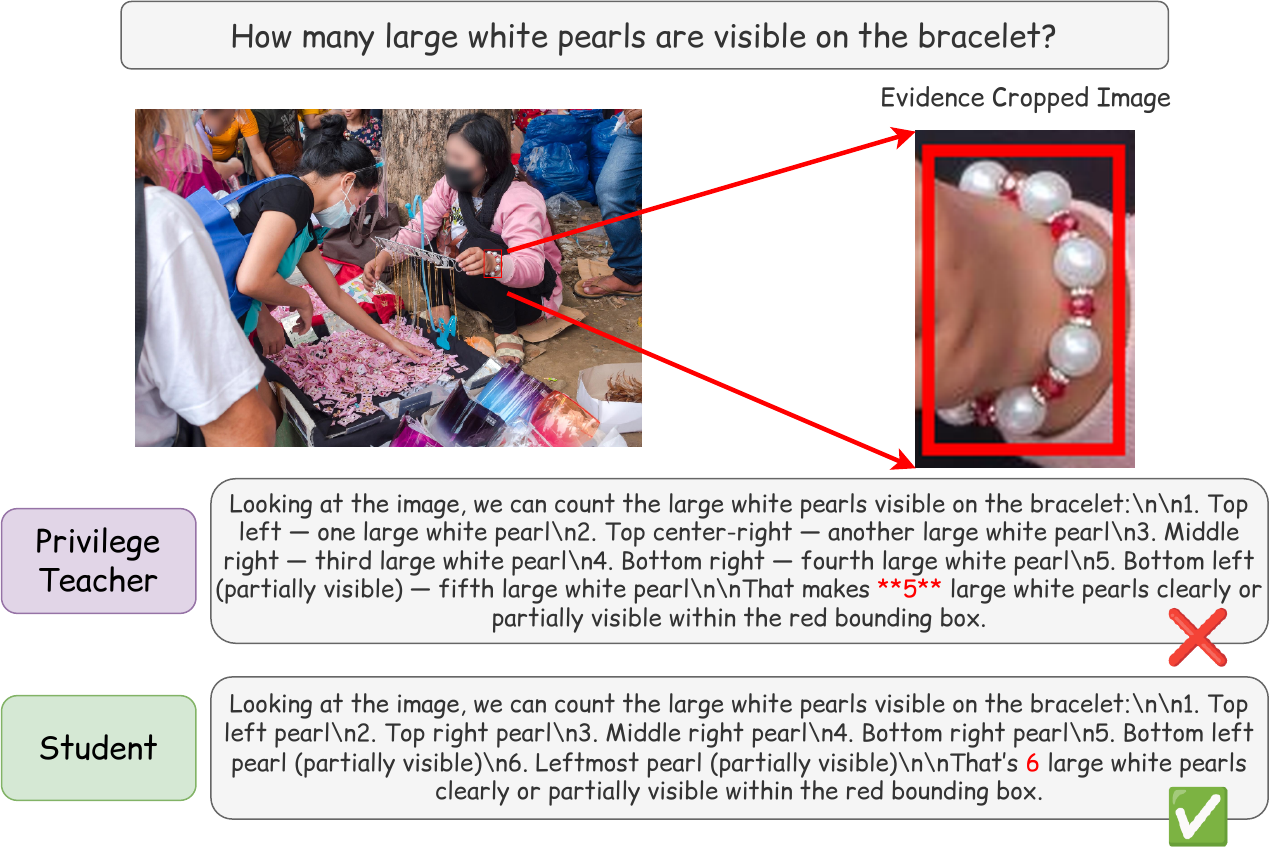}
        \caption{}
        \label{fig:teaser}
    \end{subfigure}
  
    \begin{subfigure}{0.95\linewidth}
        \centering
        \includegraphics[width=\linewidth]{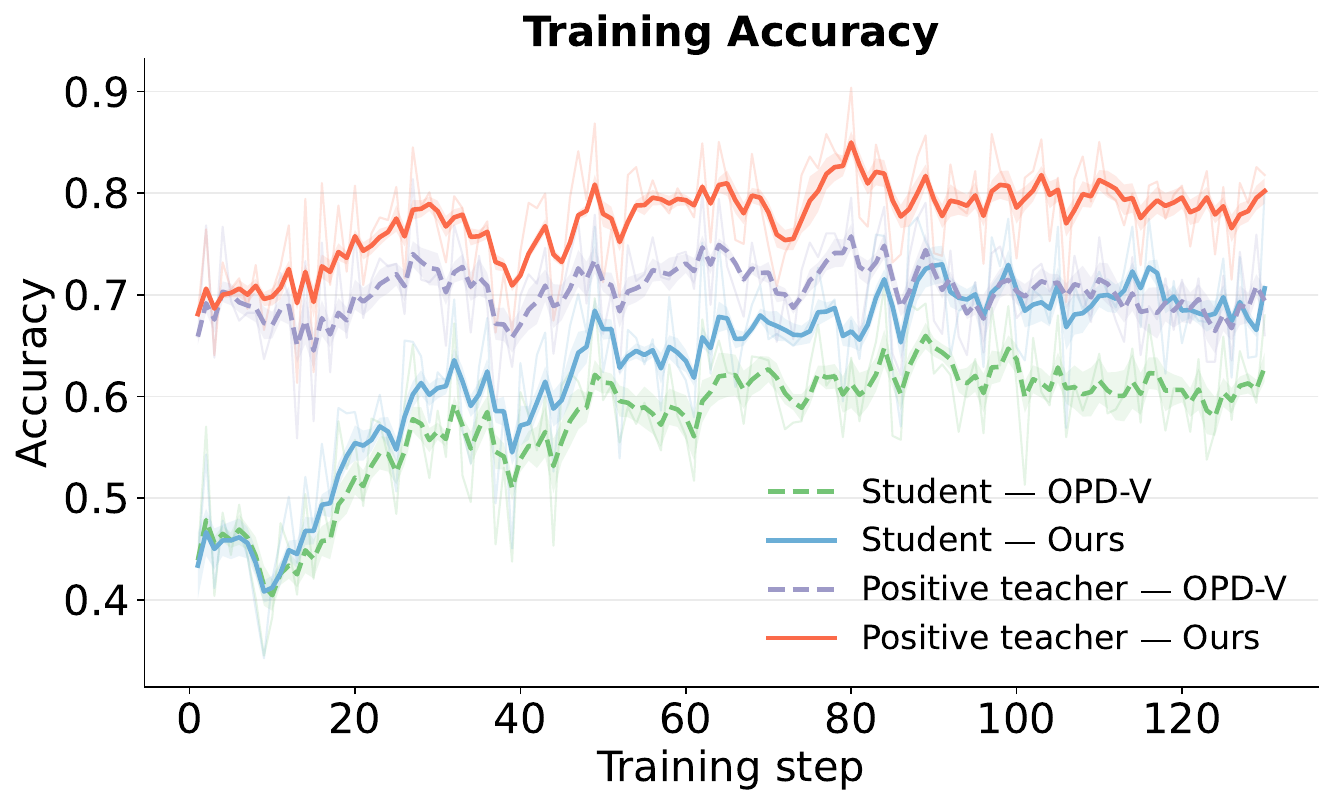}
        \caption{}
        \label{fig:training_accuracy}
    \end{subfigure}
    \caption{(a) Illustration of the misalignment between visual privilege advantage and distillation guidance: the teacher may fail to exploit local evidence or make confidently incorrect predictions, thus providing unreliable supervision. (b) Independent-answer accuracy during training: OPD-V's positive teacher shows little improvement, whereas \method improves both positive-teacher and student accuracy.}
    \label{fig:motivation}
\end{figure}

On-policy distillation (OPD) combines student sampling with dense teacher supervision by aligning student and teacher next-token distributions on student-generated prefixes~\cite{agarwal2023gkd}. On-policy self-distillation (OPSD) derives teacher targets from the same model under privileged conditions, reducing reliance on an external, stronger teacher~\cite{zhao2026opsd}. For visual tasks, Vision-OPD~\cite{yuan2026visionopd} conditions the teacher on a question-relevant image region while providing the student with the full image, thereby transferring fine-grained regional perception to the full-image policy. OPD-V~\cite{aniri2026opdv} constructs positive and negative teachers under enhanced and degraded visual conditions, respectively, and uses the resulting visual contrast to select generation positions for distillation. VA-OPD~\cite{liu2026vaopd} and VCSD~\cite{liang2026vcsd} similarly construct teacher contrasts by varying access to visual content. These approaches construct visual privilege, using differences in the visual information available to the teacher and student to guide the student’s learning along its own generated trajectories.

However, the effectiveness of distillation with privileged visual information relies on a critical premise: access to privileged visual evidence enables the teacher to provide more useful guidance. But in practice, \textit{this visual advantage does not necessarily translate into effective distillation guidance}. The teacher may fail to exploit local evidence or make confidently incorrect predictions (\cref{fig:teaser}). Student accepts the teacher's guidance during the training process unconditionally~\cite{tesd,hubotter2026reinforcement}, which can result in misleading updates. 
Controlling privileged visual inputs~\cite{yuan2026visionopd,s2vopd} or selecting generation positions~\cite{aniri2026opdv,liang2026vcsd,liu2026vaopd} regulates how teacher guidance is constructed and applied, but does not explicitly strengthen the teacher's use of privileged evidence or assess the reliability of its guidance. 
As shown in \cref{fig:training_accuracy}, OPD-V’s positive teacher exhibits nearly unchanged independent-answer accuracy throughout training and continues to fail on a substantial fraction of questions. 
These observations motivate our central question: \textit{How can we make privileged visual guidance more effective and reliable, and regulate its influence on student learning based on the teacher's reliability?}

\begin{figure*}[t]
  \centering
  \includegraphics[width=\textwidth]{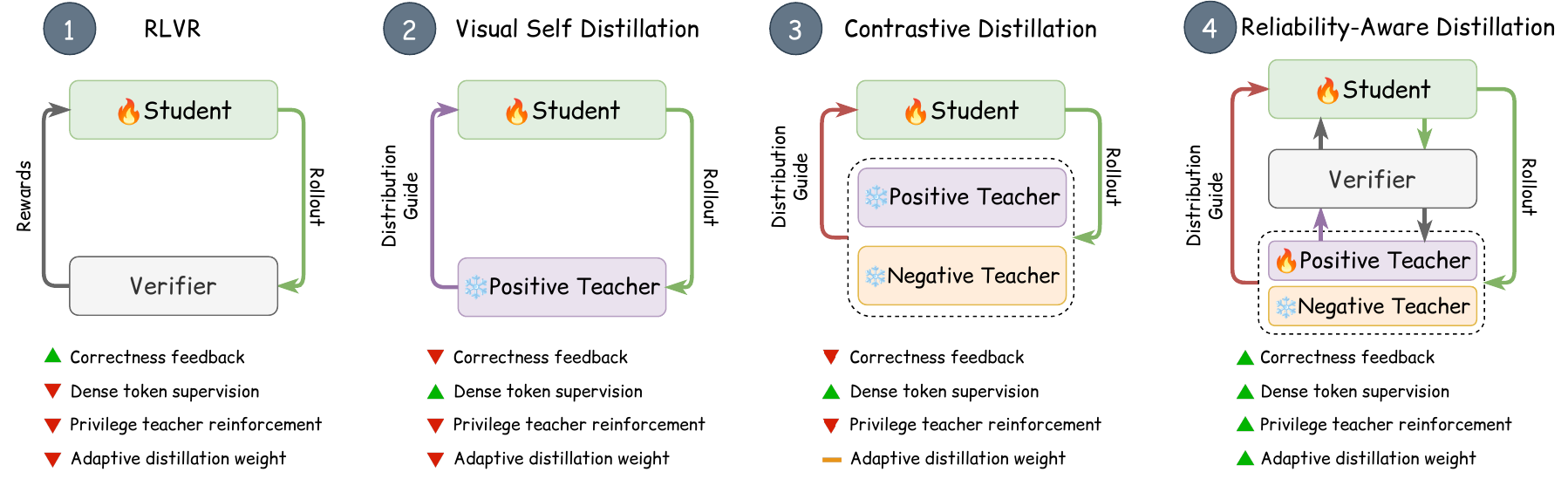}
  \caption{Comparison of representative visual post-training paradigms along four attributes. \method combines correctness feedback and dense token supervision with privileged teacher reinforcement and adaptive distillation weighting.}
  \label{fig:method_compare}
\end{figure*}

We propose \method, Reliability-Aware Visual On-Policy Distillation, a self-distillation framework that strengthens the use of privileged visual evidence and regulates its transfer through verified teacher student behavior. We independently generate and verify positive-teacher, student, and negative-teacher responses under privileged, full-image, and corrupted visual conditions, respectively. Verified positive-teacher rewards drive reinforcement learning under privileged input, directly optimizing the teacher's ability to exploit regional evidence. The empirical success rates guide query-level reliability gating, admitting distillation when the positive teacher performs at least as well as the student and the student performs no worse than the negative teacher. This degraded-view control enables guidance selection to account for both the positive teacher's advantage and performance across contrasting visual conditions.

For admitted queries, \method weights distillation according to the positive teacher's empirical success rate. Adaptive RLVR weighting further adjusts the contribution of task feedback according to the student’s current success rate. When teacher guidance is rejected, informative reward differences within the student’s own rollouts can still provide learning signals. Positive-teacher RLVR, student OPD, and student RLVR thus complement one another by improving regional perception, transferring privileged knowledge, and optimizing task performance. The improvement in both positive-teacher and student training accuracy shown in \cref{fig:training_accuracy} supports this design.

\Cref{fig:method_compare} compares \method with representative visual post-training paradigms along four attributes: correctness feedback, dense token supervision, privileged teacher reinforcement, and adaptive distillation weighting. RLVR~\cite{shao2024deepseekmath,guo2025deepseek,liu2026dapo} provides verified task feedback but lacks dense teacher guidance. Visual self-distillation~\cite{yuan2026visionopd,s2vopd} supplies token-level supervision but neither explicitly reinforces the privileged teacher nor adjusts guidance strength based on its verified reliability. Contrastive distillation~\cite{aniri2026opdv,liu2026vaopd,liang2026vcsd,wang2026cvopd} uses positive and negative teachers to refine guidance, yet visual contrast alone neither verifies the teacher's answer correctness nor strengthens its use of privileged evidence. In contrast, \method brings these four attributes together to improve the supervision source and regulate its transfer while retaining verified task feedback.

Our contributions are threefold:
\begin{itemize}[leftmargin=*,itemsep=2pt,topsep=3pt]
  \item We identify a potential misalignment between visual privilege advantage and distillation guidance, motivating teacher enhancement and guidance verification.
  \item We propose \method, a reliability-aware distillation framework that assesses teacher reliability and strengthens privileged guidance through teacher reinforcement. It regulates distillation admission and strength through reliability-aware gating and adaptive weighting, while providing complementary task-level feedback beyond distillation.
  \item Multi-benchmark evaluations demonstrate the effectiveness of \method, with improved aggregate performance and ablations supporting its key design choices.
\end{itemize}

\section{Related Work}
\label{sec:related}

\paragraph{Visual on-policy distillation.}
On-policy distillation provides teacher supervision on student-generated trajectories, reducing the mismatch between training contexts and inference-time behavior~\cite{agarwal2023gkd}. Vision-OPD transfers regional perception from a crop-conditioned teacher to a full-image student through next-token distribution alignment~\cite{yuan2026visionopd}, while Visual-OPSD distills privileged visual-thought traces into student predictions~\cite{li2026visualopsd}. Other approaches construct visual contrasts to refine supervision. OPD-V uses zoom-in and masked-image teachers to select and weight distillation positions~\cite{aniri2026opdv}. VA-OPD uses teacher-scored visual advantage to reweight rollouts and balance token losses~\cite{liu2026vaopd}, and VCSD sharpens teacher distributions through original-image and content-erased contrasts~\cite{liang2026vcsd}. S$^2$VOPD constructs teacher student asymmetry by distilling an original-image teacher into a student conditioned on an augmented, degraded view, without privileged annotations~\cite{s2vopd}. These methods construct supervision from privileged visual evidence or visual sensitivity, but neither guarantees that the resulting guidance benefits the current student. They do not explicitly strengthen the teacher's use of privileged evidence or verify its query-level competence to regulate supervision. \method addresses this gap by reinforcing the privileged teacher and using independently verified teacher student behavior to select reliable guidance and adapt its distillation strength.

\paragraph{Reliability-aware on-policy distillation.}
Existing methods address supervision reliability at different levels. EOPD\citep{eopd}, TrOPD\citep{tropd}, and GATES\citep{gates} rely on uncertainty or agreement signals, while RG-OPD\citep{rgopd} and SPOT\citep{spot} use verified student outcomes, but these methods do not directly verify the teacher's standalone competence. TGOPD\citep{tgopd} and RS-OPSD\citep{rsopsd} assess teacher reliability, but they do not explicitly strengthen the teacher's ability to exploit privileged information. TESD~\citep{tesd} enhances the teacher's guidance and adaptively weights the strength of distillation, but it does not assess whether privileged guidance offers a competence advantage over the current student. \method strengthens teachers’ use of privileged visual evidence and regulates supervision transfer through verified teacher-student behavioral relationships, while preserving task-driven learning when teacher guidance is unreliable.

\section{Method}
\label{sec:method}

\begin{figure*}[ht]
  \centering
  \includegraphics[width=0.98\textwidth]{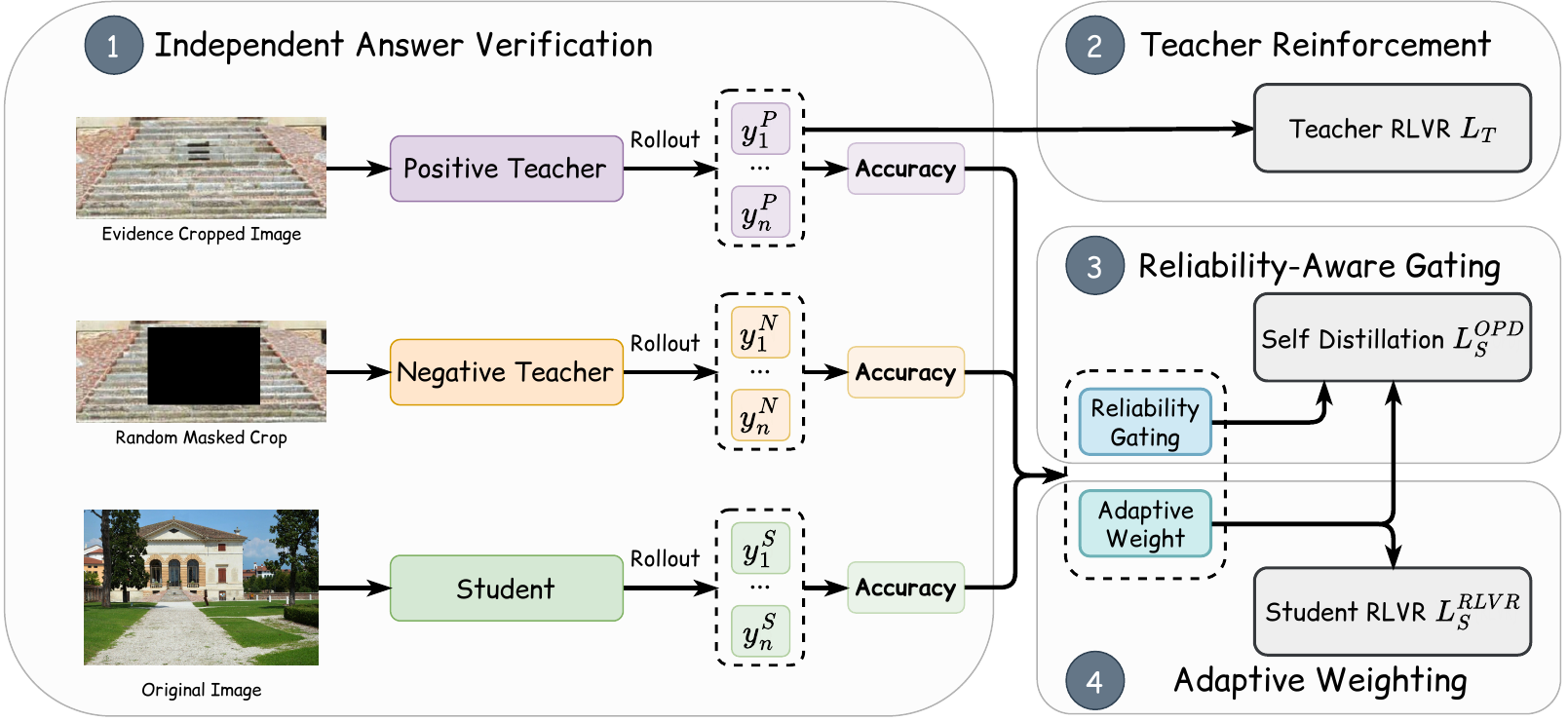}
  \caption{\textbf{Overview of \method.} Independent teacher rollouts share the same student parameter snapshot under different visual conditions. Verified positive-teacher rewards optimize the model under privileged input, while the three success rates determine distillation admission. Adaptive weights regulate accepted guidance and student RLVR according to teacher success and student reward variation, respectively.}
  \label{fig:overview}
\end{figure*}

\paragraph{Overview.}
As illustrated in \cref{fig:overview}, \method transfers privileged regional knowledge to a full-image student through four modules. \textbf{Independent answer verification} estimates query-level success rates from independently sampled responses under privileged, full-image, and corrupted visual conditions. \textbf{Privileged teacher reinforcement} uses RLVR to strengthen the teacher's ability to exploit regional evidence. \textbf{Reliability-aware gating} compares verified success rates across these conditions to determine which queries receive distillation. \textbf{Adaptive supervision weighting} scales admitted distillation according to positive-teacher success and adjusts student RLVR according to student success. The combined objectives provide task feedback even when teacher guidance is rejected.

\subsection{Independent Answer Verification}
\label{sec:setup}

We first independently verify answers under three visual conditions. Following OPD-V~\cite{aniri2026opdv}, for an image question pair $x=(I,q)$, the positive teacher observes regional evidence $x^+=(I_{\mathrm{ROI}},q)$, the student observes the original full image, and the negative teacher observes corrupted regional evidence $x^-=(I_{\mathrm{deg}},q)$. For these independent rollouts, both teachers use the same parameters as the student, only their visual inputs differ.

Under each condition, we independently sample $G$ rollouts from the same policy $\pi_{\theta_{\mathrm{old}}}$, denoted by $\hat y_+^{(i)}$, $y^{(i)}$, and $\hat y_-^{(i)}$. A verifier assigns $R_x(y)\in\{0,1\}$ by checking each final answer against the reference. The positive-teacher, student, and negative-teacher success rates are
\begin{align}
  p_x&=\frac{1}{G}\sum_{i=1}^{G}R_x(\hat y_+^{(i)}),\nonumber\\
  s_x&=\frac{1}{G}\sum_{i=1}^{G}R_x(y^{(i)}),\label{eq:rates}\\
  n_x&=\frac{1}{G}\sum_{i=1}^{G}R_x(\hat y_-^{(i)}).\nonumber
\end{align}

\subsection{Privileged Teacher Reinforcement}
\label{sec:teacher}

Access to regional evidence alone does not ensure useful guidance. We therefore reinforce the positive teacher with RLVR under $x^+$ to improve its ability to exploit this evidence. In practice, we use the GRPO objective~\cite{shao2024deepseekmath}:
\begin{equation}
  \begin{aligned}
    \mathcal L_{T}(\theta)=-\mathbb E\Big[
    \min\!\big\{r_t(\theta)A, \operatorname{clip}(r_t(\theta),1\pm\epsilon)A\big\}
    \Big].
  \end{aligned}
  \label{eq:teacherloss}
\end{equation}
The expectation averages over queries, positive-teacher rollouts, and response tokens. 
Here $r_t(\theta)$ is the importance sampling ratio under $x^+$, $A$ is the group-relative advantage from verified rewards, and $\epsilon$ is the clipping range.
As described in \cref{sec:setup}, the positive teacher uses the student's parameter snapshot during rollout. Teacher reinforcement therefore directly optimizes the student parameters $\theta$ under privileged visual input.

\subsection{Reliability-Aware Gating}
\label{sec:gate}

With privileged visual evidence, the positive teacher is expected to answer at least as accurately as the full-image student. Conversely, corrupting the key region should reduce the negative teacher's accuracy relative to the student. These expected relationships may not hold for every query. We therefore use the verified success rates to decide whether the positive teacher should guide the student on that query. Distillation is admitted by the query-level ordering gate
\begin{equation}
  h_x=\ind[p_x\geq s_x\geq n_x].
  \label{eq:gate}
\end{equation}
The condition $p_x\geq s_x$ checks the positive teacher's advantage over the student, while $s_x\geq n_x$ checks the student's performance against the corrupted-view control. Only queries satisfying this ordering receive positive-teacher distillation targets. 
If $p_x<s_x$, privileged visual input has not translated into an empirical advantage over the student, weakening the basis for trusting positive-teacher guidance. If $s_x<n_x$, the degraded-view policy outperforms the full-image student, suggesting that this advantage may reflect capabilities or priors beyond the privileged regional evidence, thus weakening the evidence that the observed teacher advantage comes from privileged regional information. We therefore conservatively exclude both cases from distillation. Queries rejected by the gate remain eligible for student RLVR, which will be discussed in \cref{sec:studentrl}.

\begin{table*}[t]
  \centering
  \small
  \setlength{\tabcolsep}{3.5pt}
  \renewcommand{\arraystretch}{1.0}
  \resizebox{0.96\textwidth}{!}{
  \begin{tabularx}{\textwidth}{@{}>{\raggedright\arraybackslash}p{0.26\textwidth}c*{7}{>{\centering\arraybackslash}X}@{}}
    \toprule
    \textbf{Method} & \textbf{Params} & \textbf{V*} & \textbf{ZoomBench} & \textbf{HR-Bench 4K} & \textbf{HR-Bench 8K} & \textbf{MME-RW EN} & \textbf{MME-RW CN} & \textbf{Avg.}\\
    \midrule
    \multicolumn{9}{c}{\textit{Closed-Source Models (Single Forward Pass)}}\\
    \midrule
    GPT-5.2~\cite{gpt52} & \missing & 79.06 & 50.89 & 81.12 & 78.38 & 72.60 & 68.80 & 71.81\\
    GPT-5.4~\cite{gpt54} & \missing & 76.96 & 52.66 & 84.00 & 77.88 & 74.20 & 70.93 & 72.77\\
    Gemini-3.1-Pro~\cite{gemini31pro} & \missing & 87.96 & 61.18 & 89.63 & 86.88 & 76.53 & 73.31 & 79.25\\
    Gemini-3.5-Flash~\cite{gemini35flash} & \missing & 89.01 & 61.42 & 89.12 & 86.62 & 75.31 & 73.97 & 79.24\\
    \midrule
    \multicolumn{9}{c}{\textit{Open-Source Baselines (Single Forward Pass)}}\\
    \midrule
    DeepEyes~\cite{zheng2025deepeyes} & 7B & 85.86 & 46.51 & 75.13 & 72.63 & 64.10 & 64.09 & 68.05\\
    Thyme~\cite{zhang2025thyme} & 7B & 82.20 & 45.09 & 77.00 & 72.00 & 64.80 & 64.59 & 67.61\\
    DeepEyesV2~\cite{hong2025deepeyesv2} & 7B & 81.68 & 44.97 & 77.88 & 73.75 & 64.90 & 65.07 & 68.04\\
    SenseNova-MARS~\cite{sensenovamars} & 8B & 92.15 & 47.81 & 83.13 & 78.38 & 67.90 & 68.90 & 73.05\\
    MiMo-VL-RL~\cite{mimovl} & 7B & 83.25 & 45.68 & 73.50 & 69.38 & 62.73 & 55.89 & 65.07\\
    ZwZ~\cite{wei2026zooming} & 8B & 87.96 & 56.69 & 83.63 & 81.75 & 66.57 & 68.09 & 74.12\\
    MiniCPM-V-4.5~\cite{minicpmv45} & 9B & 70.68 & 42.60 & 69.63 & 61.50 & 62.65 & 61.64 & 61.45\\
    GLM-4.6V~\cite{glm46v} & 106B & 86.91 & 50.06 & 82.13 & 78.88 & 65.57 & 65.62 & 71.53\\
    Qwen3-VL-Instruct~\cite{bai2025qwen3} & 235B & 91.10 & 56.09 & 86.13 & 80.38 & 71.74 & 69.04 & 75.75\\
    Qwen3.5~\cite{qwen35blog} & 397B & 87.96 & 57.16 & 89.38 & 85.50 & 74.82 & 69.82 & 77.44\\
    Kimi-K2.6~\cite{kimik26} & 1T & 88.48 & 53.14 & 81.88 & 78.00 & 69.22 & 66.13 & 72.81\\
    \midrule
    \multicolumn{9}{c}{\textit{Qwen3.5-4B Post-Training Methods (Single Forward Pass)}}\\
    \midrule
    Qwen3.5~\cite{qwen35blog} & 4B & 80.63 & 49.82 & 73.50 & 67.50 & 55.78 & 58.56 & 64.30\\
    \quad + SFT & 4B & 83.25 & 42.60 & 76.50 & 72.12 & 64.10 & 62.50 & 66.85\\
    \quad + GRPO~\cite{shao2024deepseekmath} & 4B & 85.34 & 48.20 & 78.25 & 74.50 & 66.50 & 65.10 & 69.65\\
    \quad + OPSD~\cite{zhao2026opsd} & 4B & 84.29 & 57.51 & 77.25 & 72.88 & 61.20 & 62.40 & 69.26\\
    \quad + VA-OPD~\cite{liu2026vaopd} & 4B & 86.91 & 51.20 & 80.12 & 77.50 & 68.50 & 67.10 & 71.89\\
    \quad + Vision-OPD$^{*}$~\cite{yuan2026visionopd} & 4B & \underline{89.53} & 59.29 & 79.62 & \underline{79.12} & \underline{70.97} & \underline{69.31} & 74.64\\
    \quad + OPD-V$^{*}$~\cite{aniri2026opdv} & 4B & 88.48 & \underline{59.76} & \underline{81.12} & 78.00 & 70.79 & \textbf{69.95} & \underline{74.68}\\
    \rowcolor{cyan!15}
    \quad \textbf{+ \method (Ours)} & 4B & \textbf{91.10} & \textbf{62.72} & \textbf{83.25} & \textbf{80.25} & \textbf{71.19} & 69.27 & \textbf{76.30}\\
    \bottomrule
  \end{tabularx}
  }
  \caption{Comparison with state-of-the-art MLLMs and matched Qwen3.5-4B post-training methods. Baseline scores are taken from the corresponding reports unless otherwise indicated. $^{*}$ marks our reproductions of Vision-OPD and OPD-V, evaluated under the same protocol as \method. Within the Qwen3.5-4B post-training group, \textbf{bold} and \underline{underlining} mark the best and second-best distinct scores, respectively.}
  \label{tab:main}
\end{table*}

\subsection{Adaptive Supervision Weighting}
\label{sec:distill}

\paragraph{Distillation weight.}
Passing the reliability gate does not imply equally reliable supervision for every admitted query. We therefore adapt the strength of accepted distillation signals to the positive teacher's empirical success rate:
\begin{equation}
  w_{D,x}=p_x.
  \label{eq:distillweight}
\end{equation}
The gate determines which queries receive guidance, while $w_{D,x}$ scales accepted guidance according to verified performance under privileged visual input. The success rate $p_x$ is measured from the independent rollouts in \cref{sec:setup}. For distribution targets, we follow prior visual OPD and use a positive teacher whose parameters $\phi$ are an exponential moving average (EMA) of the student parameters.
The resulting student distillation loss is
\begin{equation}
  \mathcal L_S^{\mathrm{OPD}}(\theta;\sg(\phi))
  =\mathbb E_{x,i,t}\!\left[h_x\bar w_{D,x}D_{x,i,t}\right],
  \label{eq:distillloss}
\end{equation}
where $D_{x,i,t}$ is the Jensen-Shannon divergence between the student policy $\pi_\theta$ and the EMA positive-teacher policy $\pi_\phi$ under $x$ and $x^+$ on the same student-generated prefix $y_{<t}^{(i)}$. The EMA teacher distribution is detached from gradient computation during training.

\paragraph{RLVR weight.}
\label{sec:studentrl}
Reliability gating leaves some queries without teacher-guided distillation supervision. We therefore retain student RLVR feedback to provide task supervision. Since rollout groups differ in how informative their verified outcomes are, we dynamically adjust the student's GRPO weight using its empirical success rate, emphasizing groups that contain both successful and unsuccessful responses:
\begin{equation}
  w_{R,x}=4s_x(1-s_x).
  \label{eq:dynamicgrpo}
\end{equation}
This weight reflects the variation in binary rollout rewards, increasing the contribution of groups with informative success failure contrasts. The weighted student RLVR loss is
\begin{equation}
  \begin{aligned}
    \mathcal L_S^{\mathrm{RLVR}}(\theta)=-\mathbb E\Big[
    \bar w_R\min\!\big\{&r_t(\theta)A,\\
    &\operatorname{clip}(r_t(\theta),1\pm\epsilon)A\big\}\Big],
  \end{aligned}
  \label{eq:studentrl}
\end{equation}
where $r_t(\theta)$ and $A$ denote the student's policy ratio and detached group-relative advantage under the full-image input, and $\bar w_R$ is the normalized task weight for the corresponding query. Student task feedback remains available independently of distillation admission.

Both the distillation and RLVR weights are normalized within each mini-batch following the scheme in TESD~\cite{tesd}, yielding $\bar w_{D,x}$ and $\bar w_{R,x}$, respectively.

The overall training loss combines privileged teacher reinforcement with the two student objectives:
\begin{equation}
  \begin{aligned}
    \mathcal L_{\mathrm{RAVO}}(\theta)={}&\lambda_T\mathcal L_T(\theta)
    +\lambda_D\mathcal L_S^{\mathrm{OPD}}(\theta;\sg(\phi))\\
    &+\lambda_R\mathcal L_S^{\mathrm{RLVR}}(\theta),
  \end{aligned}
  \label{eq:total}
\end{equation}
where $\lambda_T$, $\lambda_D$, and $\lambda_R$ balance the three objectives. All three losses optimize the student parameters $\theta$. The EMA teacher parameters $\phi$ are maintained through moving-average updates and receive no gradients from the OPD loss.

\section{Experiments}
\label{sec:experiments}

\subsection{Experimental Setup}
\label{sec:expsetup}

\paragraph{Evaluation Benchmarks.}
We evaluate \method on six visual question-answering benchmarks spanning fine-grained perception and broader multimodal problem solving. (1) V* Bench~\cite{wu2023vstar} tests the localization and recognition of small objects in high-resolution, visually crowded scenes. (2) ZoomBench~\cite{wei2026zooming} examines whether models can recover subtle regional evidence from full images. (3) HR-Bench 4K and (4) HR-Bench 8K~\cite{wang2024hrbench} assess fine-grained perception at 4K and 8K resolutions, respectively. These settings are challenging because image resizing can remove small details essential to answering correctly. (5) MME-RealWorld EN and (6) MME-RealWorld CN~\cite{zhang2025mmerealworld} broaden the evaluation to diverse high-resolution tasks and real-world scenarios in English and Chinese. We report full-image student accuracy in percentages, and Avg. in \cref{tab:main} is the unweighted mean of the six benchmark scores.

\paragraph{Baselines.}
We compare \method with closed-source models, large open-source MLLMs, and Qwen3.5-4B post-training baselines, including SFT, GRPO, OPSD, VA-OPD\cite{liu2026vaopd}, Vision-OPD\cite{yuan2026visionopd}, and OPD-V\cite{aniri2026opdv}. Unless otherwise indicated, baseline scores are taken from the corresponding reports. To compare Vision-OPD, OPD-V, and \method under a common evaluation protocol, we reproduce both baselines and apply the same scoring procedure to all three methods.

\paragraph{Implementation Details.}
We instantiate \method with Qwen3.5-4B~\cite{qwen35blog} and train for one epoch on 6.2K samples from Vision-OPD~\cite{yuan2026visionopd}. We report results from the checkpoint saved at the final training step.
During independent answer verification, both teachers' responses are sampled from student parameter snapshot under their respective visual inputs. This evaluation compares the current policy's competence across visual conditions, and the resulting success rates serve as an online proxy for guidance reliability.
For the OPD loss, the positive teacher tracks the same student policy through EMA updates and provides smoothed distribution targets.
We set $\lambda_T = \lambda_D = \lambda_R = 1$ and sample $G=8$ responses for each query. 

Directly comparing published method with scores obtained under our evaluation protocol can conflate model performance with differences in answer matching and judge choice. To control for these factors, we evaluate RAVO and our reproductions of OPD-V and Vision-OPD using the same scoring procedure. We first apply deterministic answer matching, then use Qwen3.8-27B~\cite{qwen38} to assess unresolved responses against the reference answers. We provide further evaluation details in the appendix.


\subsection{Main Results}
\label{sec:mainresults}

\begin{table*}[th!]
  \centering
  \small
  \setlength{\tabcolsep}{3.5pt}
  \renewcommand{\arraystretch}{1.03}
  \begin{tabular}{@{}*{10}{c}@{}}
    \toprule
    \textbf{No.} & \textbf{PTR} & \textbf{Gating}
    & \shortstack{\textbf{Adaptive}\\\textbf{Distillation}}
    & \shortstack{\textbf{Student}\\\textbf{RLVR}}
    & \textbf{V*} & \textbf{ZoomBench}
    & \textbf{HR-Bench 4K} & \textbf{HR-Bench 8K} & \textbf{Avg.}\\
    \midrule
   1 & $\checkmark$ & -- & -- & --
       & 87.43 & 62.37 & 80.38 & 79.73 & 77.48 \\
   2 & $\checkmark$ & $\checkmark$ & -- & --
       & 89.53 & 60.00 & 82.25 & 77.88 & 77.42 \\
   3 & $\checkmark$ & -- & $\checkmark$ & --
       & 86.91 & 60.12 & 80.38 & 77.12 & 76.13 \\
   4 & $\checkmark$ & $\checkmark$ & $\checkmark$ & --
       & 87.96 & \textbf{64.26} & 82.25 & 80.00 & \underline{78.62} \\
   5 & $\checkmark$ & $\checkmark$ & --  & $\checkmark$ 
       & 86.39 & 62.01 & 82.62 & \underline{80.00} &  77.76 \\
   6 & $\checkmark$ & -- & $\checkmark$  & $\checkmark$ 
       & 86.91 & 60.83 & 83.00 & 79.88 & 77.66 \\
   7 & -- & $\checkmark$ & $\checkmark$ & $\checkmark$
       & \underline{89.53} & 61.07 & \textbf{83.5} & 79.12 & 78.31 \\
    \midrule
    8 & $\checkmark$ & $\checkmark$ & $\checkmark$ & $\checkmark$
       &  \textbf{91.10} & \underline{62.72} & \underline{83.25} & \textbf{80.25} & \textbf{79.33} \\
    \bottomrule
  \end{tabular}
  \caption{Ablations on components. PTR: Privileged Teacher Reinforcement; Gating: Reliability-Aware Gating. Adaptive Distillation denotes success-rate-based distillation weighting; Student RLVR denotes the student task-feedback branch. 
  }
  \label{tab:ablation}
\end{table*}

\begin{table*}[h!]
  \centering
  \small
  \setlength{\tabcolsep}{3.5pt}
  \renewcommand{\arraystretch}{1.03}
  \begin{tabular}{@{}l*{5}{c}@{}}
    \toprule
    \textbf{Gate condition} & \textbf{V*} & \textbf{ZoomBench}
    & \textbf{HR-Bench 4K} & \textbf{HR-Bench 8K} & \textbf{Avg.}\\
    \midrule
    $p_x\geq s_x$
      & 86.91 & 61.18 & 81.75 & 79.00 & 77.21 \\
    $p_x\geq s_x\ \land\ p_x\geq n_x$
      & 88.48 & 62.60 & 82.38 & 78.88 & 78.09 \\
    $p_x\geq s_x\geq n_x$ (Ours)
      & \textbf{91.10} & \textbf{62.72} & \textbf{83.25} & \textbf{80.25} & \textbf{79.33}\\
    \bottomrule
  \end{tabular}
  \caption{Ablations on gating conditions. 
  }
  \label{tab:ablation_gating}
\end{table*}

\begin{table*}[h!]
  \centering
  \small
  \setlength{\tabcolsep}{3.5pt}
  \renewcommand{\arraystretch}{1.03}
  \begin{tabular}{@{}lc*{5}{c}@{}}
    \toprule
    \textbf{Student RLVR scope} & \textbf{Weight} & \textbf{V*} & \textbf{ZoomBench}
    & \textbf{HR-Bench 4K} & \textbf{HR-Bench 8K} & \textbf{Avg.}\\
    \midrule
    None & --
      & 87.96 & \textbf{64.26} & 82.25 & 80.00 & 78.62\\
    All queries & Fixed 0.2
      & 89.01 & 60.12 & 78.88 & 73.75 & 75.44\\
    All queries & Fixed 1
      & 85.86 & 60.36 & 81.25 & 78.62 & 76.52\\
    Rejected queries only & Adaptive
      & 87.96 & 62.84 & 82.25 & 79.50 & 78.14\\
    \midrule
    All queries (Ours) & Adaptive
      & \textbf{91.10} & 62.72 & \textbf{83.25} & \textbf{80.25} & \textbf{79.33}\\
    \bottomrule
  \end{tabular}
  \caption{Ablations on student RLVR. 
  }
  \label{tab:ablation_routing}
\end{table*}

\paragraph{Comparison with SOTA MLLMs.}

\Cref{tab:main} shows that \method achieves competitive performance with state-of-the-art MLLMs using a 4B backbone. It obtains the highest ZoomBench accuracy among all compared models at 62.72\%, exceeding Gemini-3.5-Flash by 1.30 percentage points. On V*, its 91.10\% accuracy matches Qwen3-VL-Instruct-235B and surpasses all compared closed-source models. Its six-benchmark average of 76.30\% also exceeds GPT-5.2, GPT-5.4, GLM-4.6V, Qwen3-VL-Instruct, and Kimi-K2.6. These results highlight the strong fine-grained perception capabilities achieved by \method with only 4B parameters. Its competitive six-benchmark average demonstrates the effectiveness of reliability-aware visual distillation in improving compact MLLMs.

\paragraph{Comparison with Post-Training Methods.}
Within the Qwen3.5-4B post-training group, \method achieves the highest average accuracy and the best results on five of the six benchmarks. Its 76.30\% average exceeds the reproduced Vision-OPD and OPD-V baselines, which obtain 74.64\% and 74.68\%, respectively. On ZoomBench, \method improves over these two baselines by 3.43 and 2.96 percentage points. It also reaches 83.25\% on HR-Bench 4K and 80.25\% on HR-Bench 8K, surpassing the strongest post-training baseline in each split by 2.13 and 1.13 points, respectively. The gains across the other benchmarks support combining privileged teacher reinforcement, reliable distillation, and verified student task feedback.
Additional experiments in the appendix~\ref{sec:suppl-additional-experiments} demonstrate \method's compatibility with token-level refinement.

\subsection{Ablation \& Analysis}
\label{sec:ablations}

\begin{figure}[b!]
  \centering
  \begin{subfigure}{0.95\linewidth}
    \centering
    \includegraphics[width=\linewidth]{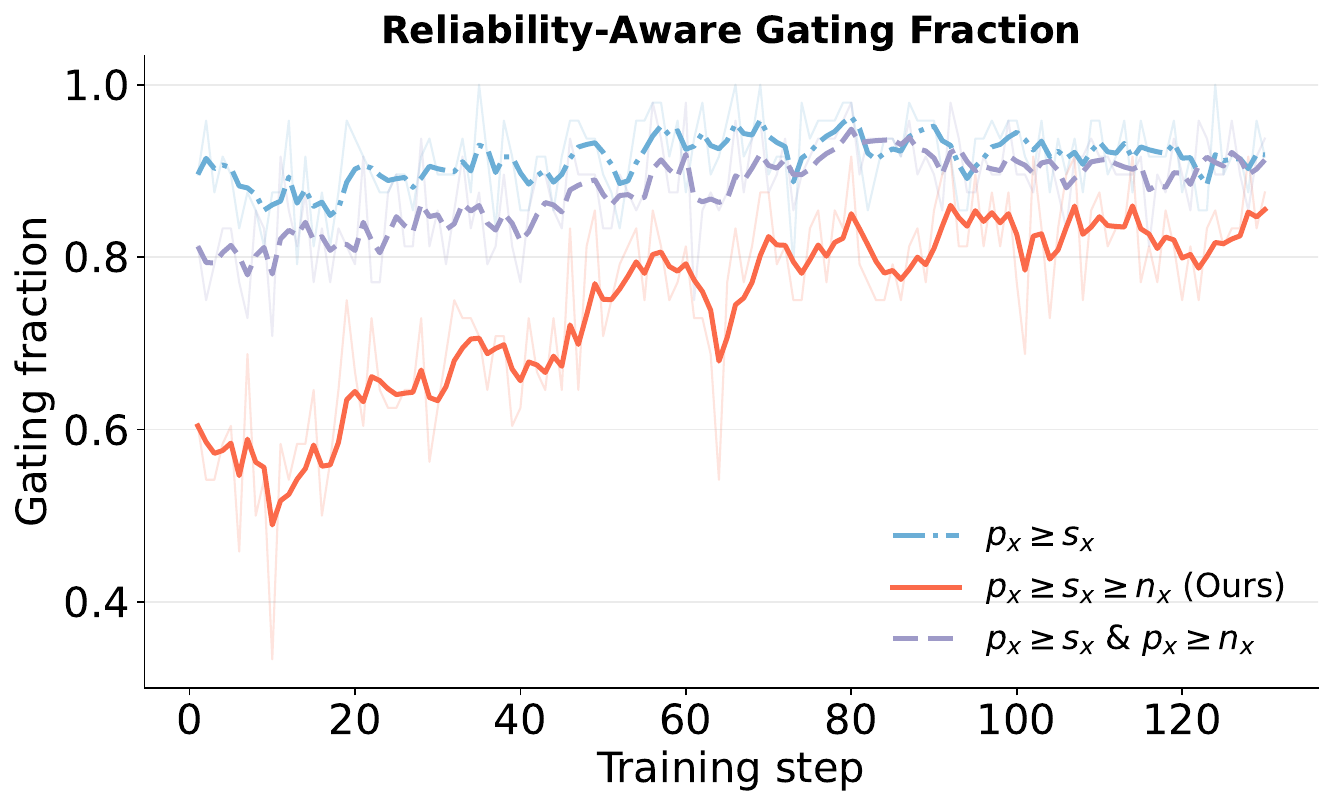}
    \caption{}
    \label{fig:gate_fraction}
  \end{subfigure}

  \begin{subfigure}{0.95\linewidth}
    \centering
    \includegraphics[width=\linewidth]{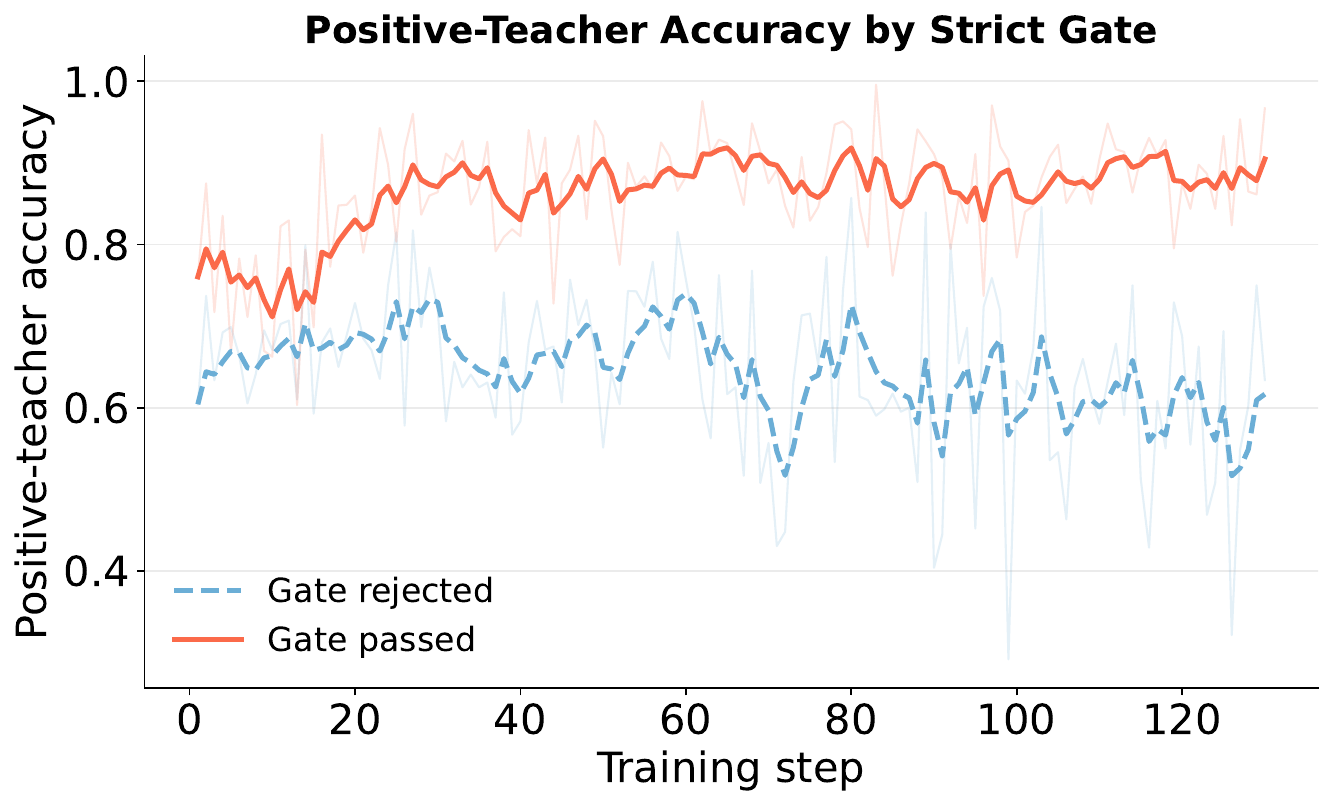}
    \caption{}
    \label{fig:gate_accuracy}
  \end{subfigure}
  \caption{(a) Gate admission fraction. (b) Positive-teacher accuracy on admitted and rejected queries.}
  \label{fig:gating_behavior}
\end{figure}

\paragraph{Ablations on Components.}
\Cref{tab:ablation} evaluates privileged teacher reinforcement, reliability-aware gating, adaptive distillation weighting, and the student RLVR branch. The complete framework (row 8) achieves the highest four-benchmark average of 79.33\%. Removing privileged teacher reinforcement (rows 7 and 8) reduces the average by 1.02 percentage points, supporting reinforcement under privileged visual input. Removing reliability-aware gating (rows 6 and 8) causes the largest average decline of 1.67 points, highlighting the importance of filtering unreliable guidance. Disabling adaptive distillation weighting (rows 5 and 8) lowers the average by 1.57 points, indicating that guidance selection and adaptive weighting both contribute to effective supervision transfer.

The incremental variants show that gating alone is insufficient: adding it to teacher reinforcement (rows 1 and 2) changes the average from 77.48\% to 77.42\%. Enabling adaptive distillation weighting (rows 2 and 4) raises the average to 78.62\%, while adding student RLVR (rows 4 and 8) yields a further 0.71-point gain to 79.33\%, supporting complementary task feedback. Row 3 corresponds to the TESD scheme~\cite{tesd}, combining teacher reinforcement and adaptive distillation weighting without gating or student RLVR. Adding gating to this scheme (rows 3 and 4) raises the average from 76.13\% to 78.62\%, showing the benefit of explicit guidance selection alongside adaptive weighting.

\paragraph{Ablations on Gating Rules.}
\Cref{tab:ablation_gating} compares three query-level gating rules. Using only $p_x\geq s_x$ ignores the negative teacher and yields a four-benchmark average of 77.21\%. Adding $p_x\geq n_x$ raises the average to 78.09\%, supporting the use of the corrupted-view control. However, this looser rule still admits queries on which the student performs worse than the negative teacher. Enforcing $p_x\geq s_x\geq n_x$ achieves 79.33\%, exceeding the two comparison rules by 2.12 and 1.24 percentage points, respectively. The ordered gate improves all four benchmarks over both alternatives, indicating that the relationship between student and negative teacher provides useful evidence during distillation beyond the positive teacher's relative competence.

\Cref{fig:gating_behavior} examines gate behavior during training, showing the admission fractions of the three rules and the positive teacher's empirical accuracy on queries admitted or rejected by \method. As shown in \cref{fig:gate_fraction}, the admission fraction of \method generally increases over training.
The less restrictive rules admit more queries but yield lower downstream accuracy in \cref{tab:ablation_gating}, indicating that accepting more distillation signals under looser gating criteria does not necessarily improve knowledge transfer. 
Meanwhile, \cref{fig:gate_accuracy} shows that the mean positive-teacher success rate on admitted queries remains high and increases during training, consistently exceeding that on rejected queries.
Together, these trends provide descriptive support for reliability-aware gating: the ordered gate admits a growing fraction of queries while retaining those with higher positive-teacher empirical accuracy.

\paragraph{Ablations on Student RLVR.}
\Cref{tab:ablation_routing} examines the weighting and scope of student RLVR. Applying it to all queries with fixed weights of 0.2 and 1 yields average accuracies of 75.44\% and 76.52\%, respectively, below the 78.62\% obtained without student RLVR. Adaptive weighting on all queries achieves the best average of 79.33\%, supporting task supervision scaled by the informativeness of student rollout rewards. Restricting adaptive RLVR to rejected queries yields 78.14\%, a drop of 1.19 percentage points. Gate admission assesses the suitability of teacher guidance rather than the informativeness of student rewards. Retaining task feedback independently of admission therefore allows it to complement distillation on admitted queries.

\begin{figure}[h]
  \centering
  \includegraphics[width=\linewidth]{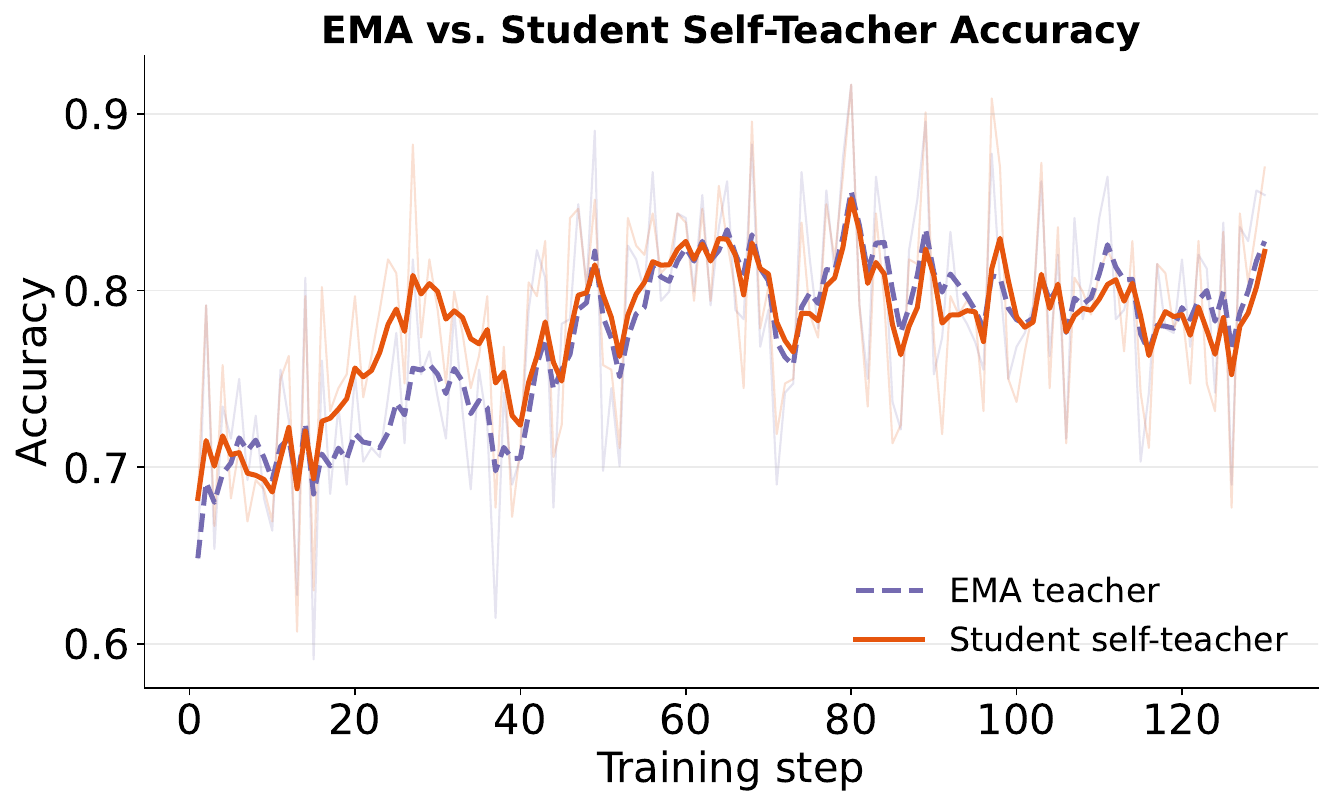}
  \caption{Online reliability proxy comparison.}
  \label{fig:ema_teacher_accuracy}
\end{figure}

\paragraph{Online Reliability Proxy.}

\Cref{fig:ema_teacher_accuracy} compares the independent-answer accuracy of the EMA positive teacher used to provide OPD targets with that of the positive teacher instantiated from the student's parameter snapshot for rollouts. Both teachers are evaluated under the same privileged regional inputs. Their accuracy curves closely track each other throughout training, indicating comparable answer-level performance under these conditions. This empirical agreement supports using the rollout-based success rate $p_x$ as an online proxy for guidance reliability in gating and adaptive distillation weighting, while retaining the EMA teacher to provide smoothed distribution targets.

\paragraph{Training Time Analysis.}
\begin{figure}[h]
  \centering
  \includegraphics[width=\linewidth]{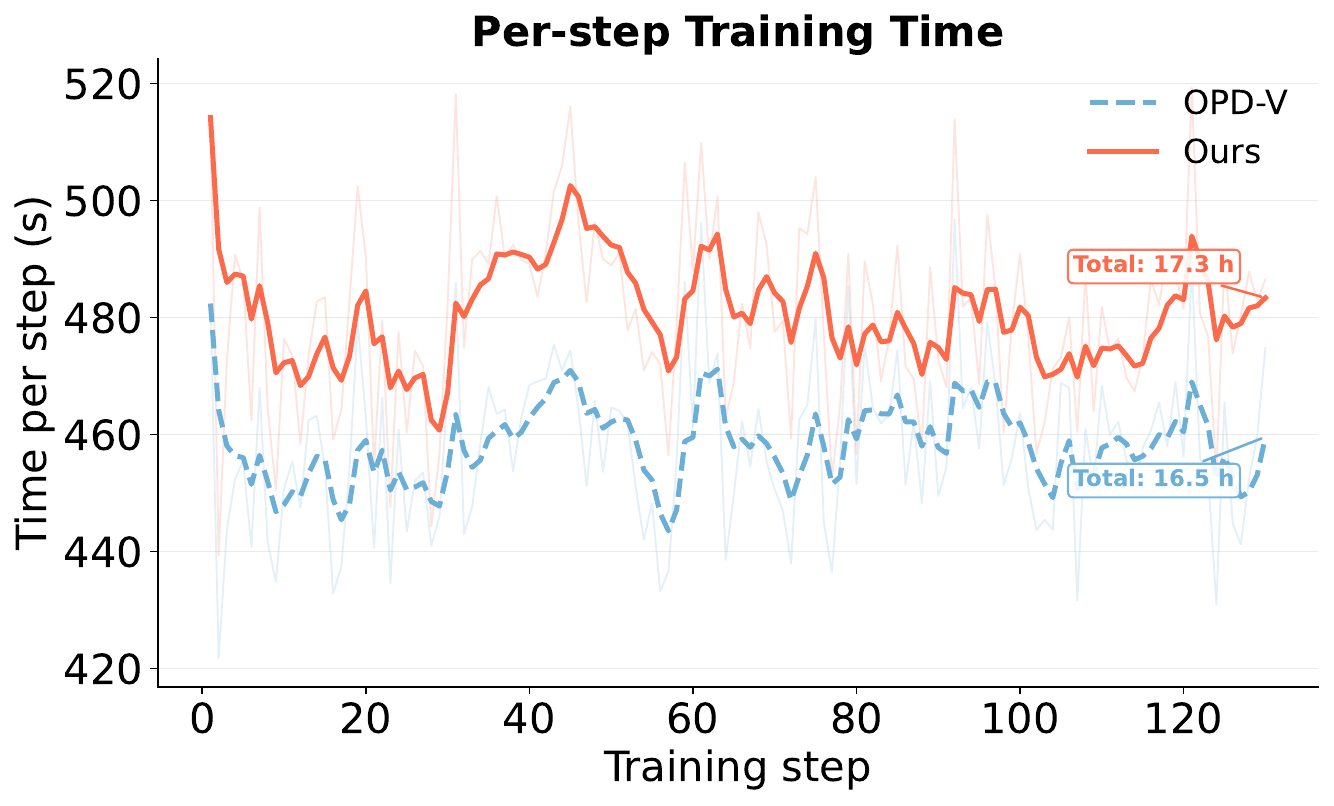}
  \caption{Training time comparison. 
  }
  \label{fig:training_time}
\end{figure}

\Cref{fig:training_time} compares the training time of \method and OPD-V under the same hardware setting. The average time per step increases from 457.8 seconds for OPD-V to 480.1 seconds for \method, with an additional 22.3 seconds, or approximately 4.87\%. The extra cost mainly comes from independently generating rollouts for the positive and negative teachers. Positive-teacher reinforcement is computed on the student parameters, so its loss can be combined with the student objectives in a single backward pass and optimizer update. Moreover, \method uses the negative teacher only for answer verification and does not require its logits on student-generated prefixes, avoiding the corresponding computation in OPD-V. 

\section{Conclusion}
\label{sec:conclusion}

We presented \method, a visual self-distillation framework that strengthens the teacher’s use of privileged regional evidence and regulates the transfer of its guidance through independently verified teacher and student behavior. By combining privileged teacher reinforcement, reliability-aware gating, and adaptive supervision weighting with student RLVR, \method guides student learning along its own generated trajectories while preserving task feedback from answer verification. Experiments on six visual question-answering benchmarks demonstrate improved average performance over the Qwen3.5-4B post-training baselines, with ablations supporting the effectiveness of the framework’s key components.

\section*{LLM Usage Statement}
We used Cursor to assist with code implementation and debugging. We used GPT~6.1~Sol for manuscript language editing, including improvements to wording, grammar, and clarity. All use was directed and supervised by the authors. These tools did not conduct autonomous research and were not used to prepare figures or tables, design experiments, generate or modify experimental results, or interpret the results. No other LLMs or generative AI tools were used beyond these stated purposes. The authors take full responsibility for the paper and code.

{
    \small
    \bibliographystyle{ieeenat_fullname}
    \bibliography{main}
}

\clearpage
\setcounter{page}{1}
\maketitlesupplementary
\appendix

\section{Evaluation Protocol}
\label{sec:suppl-evaluation}

We evaluate \method on six visual question-answering benchmarks: V* Bench~\cite{wu2023vstar}, ZoomBench~\cite{wei2026zooming}, HR-Bench 4K and 8K~\cite{wang2024hrbench}, and MME-RealWorld EN and CN~\cite{zhang2025mmerealworld}. All results use full-image student input. \Cref{tab:suppl-benchmarks} summarizes the evaluation sample counts and scoring rules; the common scoring procedure for \method and our reproduced baselines is described below.

\begin{table*}[t]
  \centering
  \small
  \setlength{\tabcolsep}{6pt}
  \renewcommand{\arraystretch}{1.15}
  \begin{tabular}{@{}lc>{\raggedright\arraybackslash}p{0.55\textwidth}@{}}
    \toprule
    \textbf{Benchmark} & \textbf{Samples} & \textbf{Scoring Rule}\\
    \midrule
    V* Bench & 191
      & MathRuler equivalence check, followed by strict final-option matching; judge unresolved responses against the reference answer.\\
    ZoomBench & 845
      & MathRuler equivalence check for all questions; strict final-option matching for multiple-choice questions; judge unresolved responses.\\
    HR-Bench 4K & 800
      & MathRuler equivalence check and strict final-option matching for each cyclic option permutation; judge unresolved responses.\\
    HR-Bench 8K & 800
      & Apply the same multiple-choice matching and judge assessment as HR-Bench 4K.\\
    MME-RealWorld EN & 23,609
      & MathRuler equivalence check and strict final-option matching on the English subset; judge unresolved responses.\\
    MME-RealWorld CN & 5,917
      & Apply the same multiple-choice matching and judge assessment to the Chinese subset.\\
    \bottomrule
  \end{tabular}
  \caption{Evaluation sample counts and scoring rules.}
  \label{tab:suppl-benchmarks}
\end{table*}

\paragraph{Issues in prior evaluation procedures.}
The Vision-OPD evaluation code~\cite{yuan2026visionopd} extracts the first letter in the range A-F from a response. In longer responses, this can mistake a letter in ordinary text or an intermediate option for the final answer, especially when the model revises its initial choice. OPD-V~\cite{aniri2026opdv} uses the post-trained model itself as the judge, which can inflate reported accuracy by incorrectly accepting the model's own responses. We address these issues by applying a common answer-extraction procedure and a fixed external judge to \method and both reproduced baselines.

\paragraph{Unified answer extraction and scoring.}
We first remove the thinking content from each response. If answer blocks of the form \texttt{\textless answer\textgreater...\textless/answer\textgreater} are present, we retain the last block. Otherwise, if the response contains \texttt{Answer:}, we retain the substring beginning at its last occurrence. If neither marker is present, we keep the response after removing the thinking content. Subsequent matching and judge assessment operate on this cleaned response.

We first use MathRuler to check whether the cleaned prediction and reference answer are equivalent. If equivalence is not established and the question is multiple-choice, we extract the reference option from A--F and search the prediction for explicit final-answer expressions, such as ``Final answer: B,'' ``Correct answer is B,'' ``Final choice: B,'' or ``Therefore, the answer is B.'' When several candidates occur, we select the last one. If no explicit expression is found, we check whether the entire response consists of a single option, such as \texttt{B}, \texttt{(B)}, or \texttt{B.}; otherwise, we search backward from the end for an option appearing alone on a line. An unambiguous extracted option is compared directly with the reference option. If no final option can be identified, the response is passed to the judge rather than assigning a choice from incidental letters.

Unresolved responses are assessed by Qwen3.8-27B~\cite{qwen38}, which receives the question, reference answer, and cleaned response. For multiple-choice questions, the judge is explicitly instructed to ignore other options mentioned during reasoning and assess correctness solely from the final option letter or option text. It returns a binary decision, with variants such as \texttt{YES}, \texttt{Yes.}, and \texttt{No.} normalized to \texttt{Yes} or \texttt{No}. Using the same cleaning, matching, and judge procedure across methods reduces scoring errors caused by intermediate conclusions and answer revisions.

We report accuracy as the percentage of evaluated responses marked correct. The main-table average is the unweighted mean of the six benchmark accuracies. Component, gating, and student-RLVR ablations report the unweighted mean over V* Bench, ZoomBench, HR-Bench 4K, and HR-Bench 8K. Each benchmark therefore contributes equally to its corresponding average, irrespective of its number of evaluation examples.

\section{RAVO Algorithm}
\label{sec:suppl-algorithm}

\Cref{alg:ravo} specifies how verified outcomes and distribution supervision are combined during training. Each iteration samples $G$ independent responses under privileged, full-image, and corrupted visual conditions using the same student parameters. The verifier supplies rewards for teacher and student RLVR and empirical success rates $p_x$, $s_x$, and $n_x$ for supervision control. The ordering $p_x\geq s_x\geq n_x$ determines distillation admission, while $p_x$ and $4s_x(1-s_x)$ determine the distillation and student-RLVR weights, respectively. The two weight sets are separately normalized across the mini-batch. The EMA positive teacher then supplies detached next-token distributions on student-generated prefixes, and their JSD alignment is weighted and gated to form the OPD loss. Teacher reinforcement and student RLVR apply independently of gate admission. All three losses jointly update the student, followed by an EMA teacher update.

\paragraph{Weight normalization.}
Following TESD~\cite{tesd}, we normalize the distillation and student-RLVR weights separately within each mini-batch $\mathcal B$. We first apply softmax to each set of raw weights, then multiply by the batch size:
\begin{equation}
  \begin{aligned}
    \bar w_{D,x}&=|\mathcal B|\frac{\exp(w_{D,x})}{\sum_{x'\in\mathcal B}\exp(w_{D,x'})},\\
    \bar w_{R,x}&=|\mathcal B|\frac{\exp(w_{R,x})}{\sum_{x'\in\mathcal B}\exp(w_{R,x'})}.
  \end{aligned}
  \label{eq:suppl-weightnorm}
\end{equation}
Scaling by $|\mathcal B|$ gives each set of normalized weights a batch mean of one, maintaining the overall scale of the weighted losses. Both normalized weights are detached from gradient computation.

\begin{algorithm*}[t]
  \caption{\method Training}
  \label{alg:ravo}
  \small
  \begin{algorithmic}[1]
    \Require Training set $\mathcal D$, student policy $\pi_\theta$, verifier $R_x$, rollout group size $G$
    \Require EMA rate $\alpha$, GRPO clipping range $\epsilon$, loss coefficients $\lambda_T$, $\lambda_D$, and $\lambda_R$
    \Ensure Updated student parameters $\theta$
    \State Initialize EMA teacher parameters $\phi\gets\theta$
    \For{each training step}
      \State Sample a mini-batch $\mathcal B\subset\mathcal D$
      \For{each query $x=(I,q)\in\mathcal B$}
        \State Obtain the question-relevant region $I_{\mathrm{ROI}}$ and construct its corrupted view $I_{\mathrm{deg}}$
        \State Set $x^+\gets(I_{\mathrm{ROI}},q)$ and $x^-\gets(I_{\mathrm{deg}},q)$
        \For{$i=1,\ldots,G$}
          \State Independently sample $\hat y_+^{(i)}\sim\pi_\theta(\cdot\mid x^+)$, $y^{(i)}\sim\pi_\theta(\cdot\mid x)$, and $\hat y_-^{(i)}\sim\pi_\theta(\cdot\mid x^-)$
          \State Verify $R_+^{(i)}\gets R_x(\hat y_+^{(i)})$, $R_S^{(i)}\gets R_x(y^{(i)})$, and $R_-^{(i)}\gets R_x(\hat y_-^{(i)})$
        \EndFor
        \State Compute $p_x\gets\frac1G\sum_iR_+^{(i)}$, $s_x\gets\frac1G\sum_iR_S^{(i)}$, and $n_x\gets\frac1G\sum_iR_-^{(i)}$
        \State Compute detached group-relative advantages $A_+$ and $A_S$ from $\{R_+^{(i)}\}$ and $\{R_S^{(i)}\}$, respectively
        \State Set $h_x\gets\ind[p_x\geq s_x\geq n_x]$, $w_{D,x}\gets p_x$, and $w_{R,x}\gets4s_x(1-s_x)$
      \EndFor
      \State $\bar{\boldsymbol w}_D\gets\sg\!\left[|\mathcal B|\operatorname{softmax}\!\left((w_{D,x})_{x\in\mathcal B}\right)\right]$
      \State $\bar{\boldsymbol w}_R\gets\sg\!\left[|\mathcal B|\operatorname{softmax}\!\left((w_{R,x})_{x\in\mathcal B}\right)\right]$
      \State Compute GRPO token probability ratios $r_t^+(\theta)$ under $x^+$ and $r_t^S(\theta)$ under $x$ relative to the rollout policy
      \State $\mathcal L_T(\theta)\gets-\mathbb E_{x,i,t}\!\left[\min\!\left\{r_t^+(\theta)A_+,\operatorname{clip}(r_t^+(\theta),1-\epsilon,1+\epsilon)A_+\right\}\right]$
      \State $\mathcal L_S^{\mathrm{RLVR}}(\theta)\gets-\mathbb E_{x,i,t}\!\left[\bar w_{R,x}\min\!\left\{r_t^S(\theta)A_S,\operatorname{clip}(r_t^S(\theta),1-\epsilon,1+\epsilon)A_S\right\}\right]$
      \State $\displaystyle\mathcal L_S^{\mathrm{OPD}}(\theta)\gets\mathbb E_x\!\left[\frac{1}{G}\sum_{i=1}^{G}\frac{h_x\bar w_{D,x}}{|y^{(i)}|}\sum_{t=1}^{|y^{(i)}|}\JSD\!\left(\pi_\theta(\cdot\mid x,y_{<t}^{(i)}),\sg[\pi_\phi(\cdot\mid x^+,y_{<t}^{(i)})]\right)\right]$
      \State Combine $\mathcal L\gets\lambda_T\mathcal L_T+\lambda_D\mathcal L_S^{\mathrm{OPD}}+\lambda_R\mathcal L_S^{\mathrm{RLVR}}$
      \State Update $\theta$ by minimizing $\mathcal L$ with a single backward pass and optimizer update
      \State Update the EMA teacher: $\phi\gets(1-\alpha)\phi+\alpha\theta$
    \EndFor
  \end{algorithmic}
\end{algorithm*}

\section{Training Configuration Details}
\label{sec:suppl-training}

\Cref{tab:suppl-training} summarizes the parameters governing training scale, rollout collection, and teacher updates. We initialize the student from Qwen3.5-4B~\cite{qwen35blog} and train on approximately 6.2K samples from Vision-OPD~\cite{yuan2026visionopd} for one epoch, comprising 130 training steps. Training uses 1 node with 4 GPUs. Both the training batch size and actor update mini-batch size are 48, so each sampled batch is used directly for the actor update. With $G=8$, each query contributes eight independent responses under each of the privileged, full-image, and corrupted visual conditions.

The maximum prompt length of 8,192 tokens bounds the image and textual context, while the 1,024-token response limit caps rollout length and the number of positions used for supervision. The positive teacher receives the regional image from the \texttt{bbox\_images} field, and the negative teacher receives the same image with a randomly selected rectangle replaced by black pixels. Top-$K$ Jensen--Shannon distillation uses $K=100$ to define the candidate support, with a tail bucket retaining the probability mass outside this set.

The positive teacher providing distillation targets is updated by EMA after each student update, with $\phi\leftarrow0.95\phi+0.05\theta$. The EMA rate of 0.05 controls the contribution of the updated student weights, smoothing the teacher's distribution targets.

\begin{table*}[t]
  \centering
  \small
  \setlength{\tabcolsep}{6pt}
  \renewcommand{\arraystretch}{1.05}
  \begin{tabularx}{\textwidth}{@{}l>{\raggedright\arraybackslash}p{0.27\textwidth}X@{}}
    \toprule
    \textbf{Setting} & \textbf{Value} & \textbf{Role}\\
    \midrule
    Backbone & Qwen3.5-4B & Student initialization\\

    GPU allocation & 1 node with 4 GPUs & Training worker allocation\\
    Training batch size & 48 & Mini-batch size per training step\\
    Actor update mini-batch size & 48 & Mini-batch size for actor update\\
    Total training steps & 130 & Total number of training steps\\
    Rollouts per condition & $G=8$ & Responses per query under each visual condition\\
    Maximum prompt length & 8,192 tokens & Prompt truncation limit\\
    Maximum response length & 1,024 tokens & Rollout generation limit\\
    Training epochs & 1 & Passes over the training set\\
    Optimizer & AdamW & Student parameter optimization\\
    AdamW betas & $(0.9, 0.999)$ & First- and second-moment decay rates\\
    Weight decay & 0.01 & Decoupled weight regularization\\
    Learning rate & $2\times10^{-6}$ & Learning rate after warmup\\
    Learning rate scheduler & Constant with linear warmup & Linear warmup followed by a constant learning rate\\
    Warmup steps & 10 & Number of linear warmup steps\\
    Distillation objective & Jensen-Shannon divergence & Token-level distribution matching\\
    Top-$K$ size & 100 & Candidate set for distillation distributions\\
    Independent rollout policy & Student parameters & Shared policy across the three visual conditions\\
    Distillation teacher update & EMA of student weights & Detached distribution targets\\
    Teacher EMA rate & 0.05 & Student-weight coefficient in the EMA update\\
    Positive teacher image field & bbox\_images & Source of privileged regional evidence\\
    Negative image operation & Mask Image & Random rectangular masking of privileged regional image \\
    Gate condition & $p_x\geq s_x\geq n_x$ & Query-level distillation admission\\
    Raw distillation weight & $p_x$ & Positive-teacher accuracy weighting\\
    Raw student-RLVR weight & $4s_x(1-s_x)$ & Student reward-variation weighting\\
    Loss coefficients & $\lambda_T=\lambda_D=\lambda_R=1$ & Balance of the three objectives\\
    Rollout correction mode & Token & Token-level importance correction\\
    Rollout correction threshold & 2.0 & Correction clipping threshold\\
    Evaluation checkpoint & Final training step & Checkpoint used for benchmark evaluation\\
    Validation frequency & $-1$ & Periodic validation disabled\\
    \bottomrule
  \end{tabularx}
  \caption{Training configuration for \method.}
  \label{tab:suppl-training}
\end{table*}

\begin{table*}[ht]
  \centering
  \small
  \setlength{\tabcolsep}{3pt}
  \renewcommand{\arraystretch}{1.0}
  \resizebox{0.96\textwidth}{!}{
  \begin{tabularx}{\textwidth}{@{}>{\raggedright\arraybackslash}p{0.26\textwidth}c*{7}{>{\centering\arraybackslash}X}@{}}
    \toprule
    \textbf{Method} & \textbf{Params} & \textbf{V*} & \shortstack{\textbf{Zoom}\\\textbf{Bench}} & \shortstack{\textbf{HR-Bench}\\\textbf{4K}} & \shortstack{\textbf{HR-Bench}\\\textbf{8K}} & \shortstack{\textbf{MME-RW}\\\textbf{EN}} & \shortstack{\textbf{MME-RW}\\\textbf{CN}} & \textbf{Avg.}\\
    \midrule
    \multicolumn{9}{c}{\textit{Qwen3.5-4B Post-Training Methods (Single Forward Pass)}}\\
    \midrule
    Qwen3.5~\cite{qwen35blog} & 4B & 80.63 & 49.82 & 73.50 & 67.50 & 55.78 & 58.56 & 64.30\\
    \quad + SFT & 4B & 83.25 & 42.60 & 76.50 & 72.12 & 64.10 & 62.50 & 66.85\\
    \quad + GRPO~\cite{shao2024deepseekmath} & 4B & 85.34 & 48.20 & 78.25 & 74.50 & 66.50 & 65.10 & 69.65\\
    \quad + OPSD~\cite{zhao2026opsd} & 4B & 84.29 & 57.51 & 77.25 & 72.88 & 61.20 & 62.40 & 69.26\\
    \quad + VA-OPD~\cite{liu2026vaopd} & 4B & 86.91 & 51.20 & 80.12 & 77.50 & 68.50 & 67.10 & 71.89\\
    \quad + Vision-OPD$^{*}$~\cite{yuan2026visionopd} & 4B & 89.53 & 59.29 & 79.62 & 79.12 & 70.97 & 69.31 & 74.64\\
    \quad + OPD-V$^{*}$~\cite{aniri2026opdv} & 4B & 88.48 & 59.76 & 81.12 & 78.00 & 70.79 & 69.95 & 74.68\\
    \rowcolor{cyan!15}
    \quad \textbf{+ \method} & 4B & 91.10 & \textbf{62.72} & 83.25 & 80.25 & 71.19 & 69.27 & 76.30\\
    \quad + VAD$^{*}$~\cite{zhang2026vad} & 4B & \underline{92.67} & 61.07 & \underline{85.50} & \underline{81.50} & \textbf{73.02} & \underline{70.49} & \underline{77.38}\\
    \rowcolor{cyan!15}
    \quad \textbf{+ \method\ \& VAD} & 4B & \textbf{94.24} & \underline{61.18} & \textbf{86.50} & \textbf{83.00} & \underline{72.75} & \textbf{72.73} & \textbf{78.40}\\
    \midrule
    \multicolumn{9}{c}{\textit{Qwen3.5-9B Post-Training Methods (Single Forward Pass)}}\\
    \midrule
    Qwen3.5$^{*}$~\cite{qwen35blog} & 9B & 85.86 & 52.31 & 83.88 & 79.62 & 70.26 & 67.33 & 73.21\\
    \quad + Vision-OPD$^{*}$~\cite{yuan2026visionopd} & 9B & 89.53 & \textbf{64.14} & 83.38 & 79.75 & 68.33 & 67.92 & 75.51\\
    \quad + OPD-V$^{*}$~\cite{aniri2026opdv} & 9B & 90.58 & \underline{63.67} & 85.25 & 83.50 & 71.76 & \underline{70.34} & 77.52\\
    \rowcolor{cyan!15}
    \quad \textbf{+ \method} & 9B & \underline{91.62} & 63.43 & \underline{86.38} & \underline{84.62} & \underline{73.16} & 70.05 & \underline{78.21} \\
    \rowcolor{cyan!15}
    \quad \textbf{+ \method\ \& VAD} & 9B & \textbf{94.24} & 63.43 & \textbf{86.62} & \textbf{85.00} & \textbf{73.38} & \textbf{71.54} & \textbf{79.04}\\
    \bottomrule
  \end{tabularx}
  }
  \caption{Additional experiments with Qwen3.5-4B and Qwen3.5-9B, including integration of \method with token-level Visual Attribution Distillation (VAD). $^{*}$ marks our reproduced baselines evaluated under the common protocol. \textbf{Bold} and \underline{underlining} mark the best and second-best distinct scores.}
  \label{tab:suppl-token-integration}
\end{table*}

\section{Additional Experiments}
\label{sec:suppl-additional-experiments}

\paragraph{Integration with Token-Level Refinement}
\method regulates self-distillation at the query level, making it directly compatible with methods that refine token-level supervision. We evaluate this compatibility using Visual Attribution Distillation (VAD)~\cite{zhang2026vad}. At each student-generated prefix, VAD contrasts teacher predictions under evidence-present and evidence-degraded views to estimate the visually attributable component of the teacher correction, then uses this component to reconstruct a token-level learning target around the student's current distribution. To integrate VAD with \method, we replace the standard OPD loss on gate-admitted queries with VAD's self-distillation objective, while reliability-aware gating, privileged teacher reinforcement, student RLVR, and both adaptive supervision weights retain their original settings. This combination selects and scales guidance at the query level while refining its visual content at the token level. We train \method, VAD, and their combination for one epoch on the same approximately 6.2K samples from Vision-OPD~\cite{yuan2026visionopd} and evaluate each using only the checkpoint saved at the final training step.

\Cref{tab:suppl-token-integration} compares the combined framework with the Qwen3.5-4B post-training methods. Integrating \method with VAD raises the six-benchmark average from 77.38\% to 78.40\%, a gain of 1.02 percentage points, and improves five of the six benchmarks over VAD alone. The combined framework also exceeds \method's 76.30\% average by 2.10 points and achieves the highest average among the compared methods. These gains support the complementarity of query-level reliability control and token-level target reconstruction: \method strengthens and regulates the supervision source, while VAD refines the visual corrections transferred within admitted queries.

\paragraph{Scaling to a 9B Backbone}
We further instantiate \method with Qwen3.5-9B to evaluate its effectiveness with a larger backbone. As shown in \cref{tab:suppl-token-integration}, \method achieves a six-benchmark average of 78.21\%, improving over the initial model's 73.21\% by 5.00 percentage points. It also exceeds the Vision-OPD and OPD-V baselines by 2.70 and 0.69 points, respectively. Combining \method with VAD further raises the average to 79.04\%, a gain of 0.83 points over \method alone, with improvements on five benchmarks and unchanged ZoomBench accuracy. These results show that query-level reliability control remains effective with the 9B backbone and continues to benefit from token-level refinement.

\section{Training Dynamics}
\label{sec:suppl-dynamics}

\begin{figure}[t]
  \centering
  \begin{subfigure}{0.95\linewidth}
    \centering
    \includegraphics[width=\linewidth]{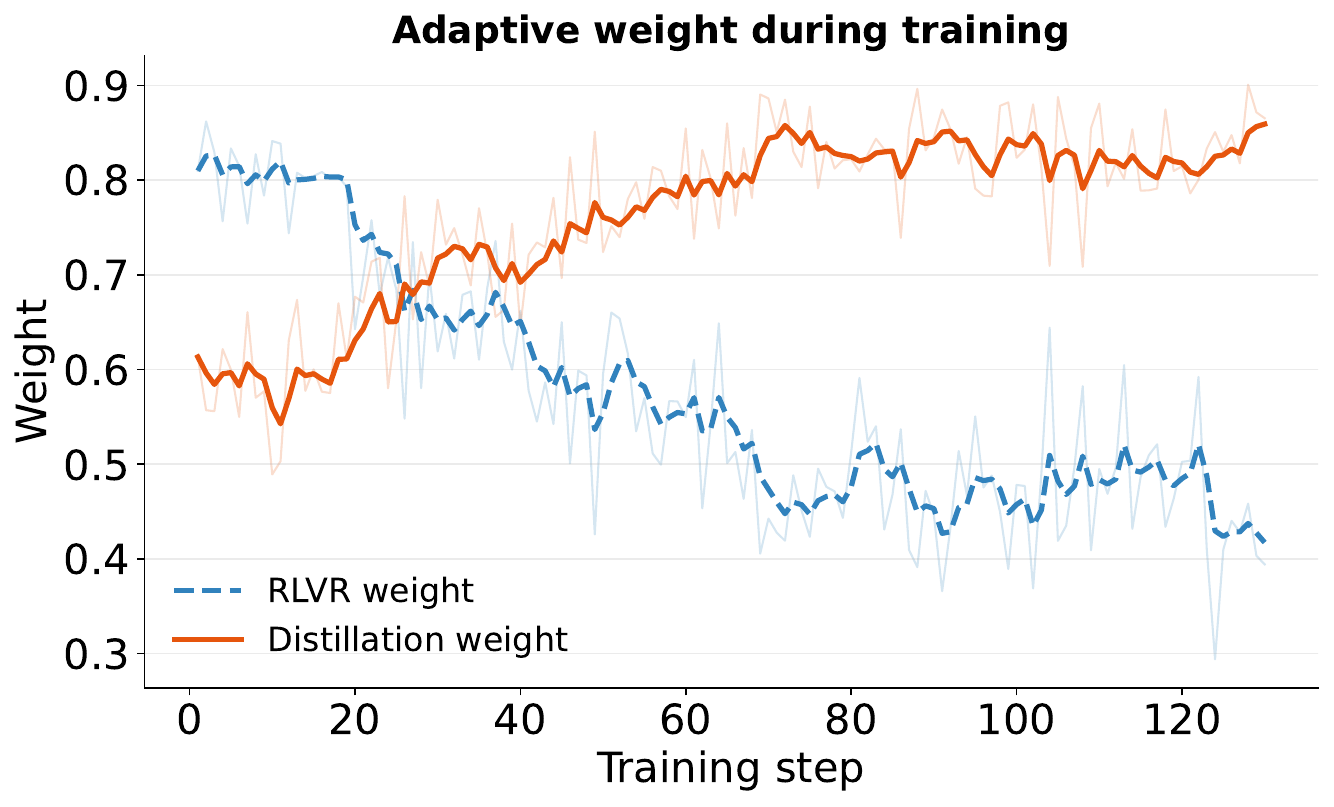}
    \caption{}
    \label{fig:suppl-adaptive-weights}
  \end{subfigure}

  \begin{subfigure}{0.95\linewidth}
    \centering
    \includegraphics[width=\linewidth]{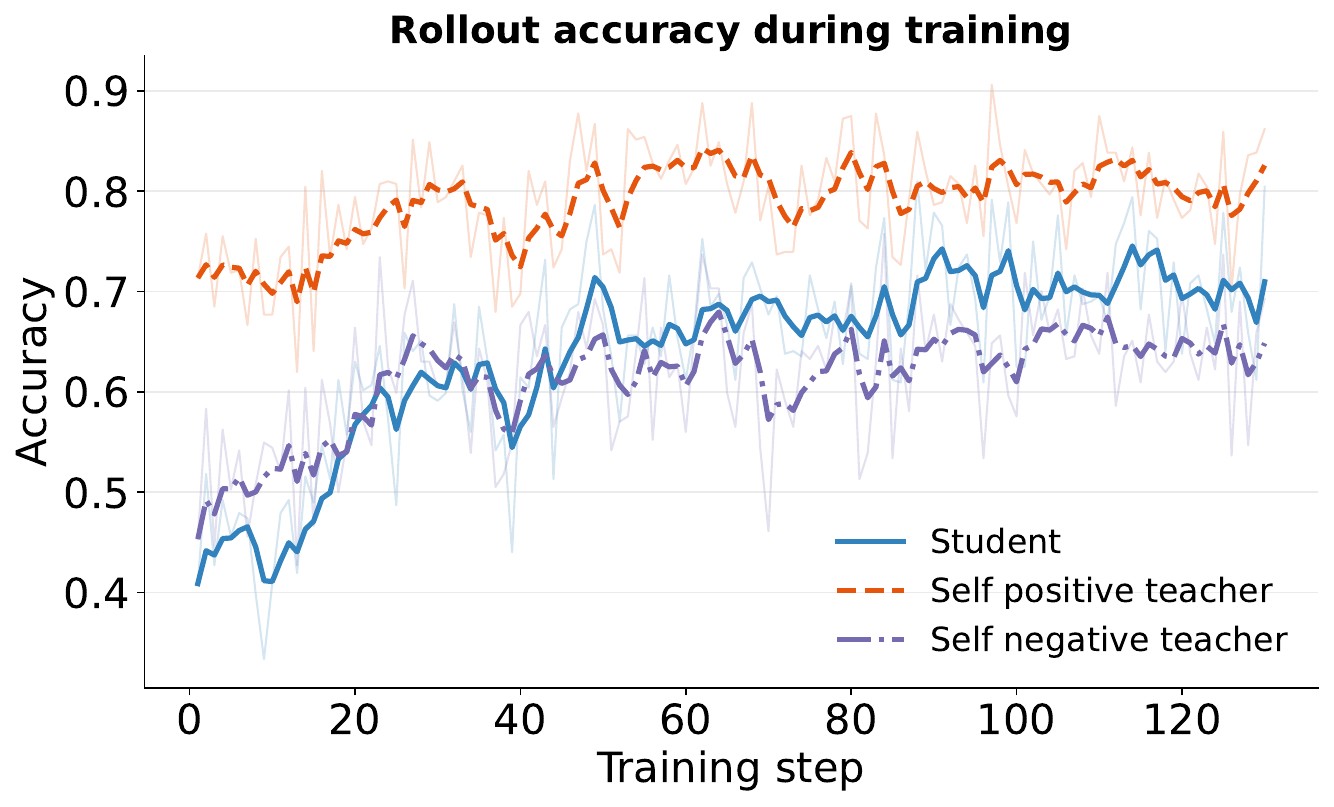}
    \caption{}
    \label{fig:suppl-rollout-accuracy}
  \end{subfigure}

  \begin{subfigure}{0.95\linewidth}
    \centering
    \includegraphics[width=\linewidth]{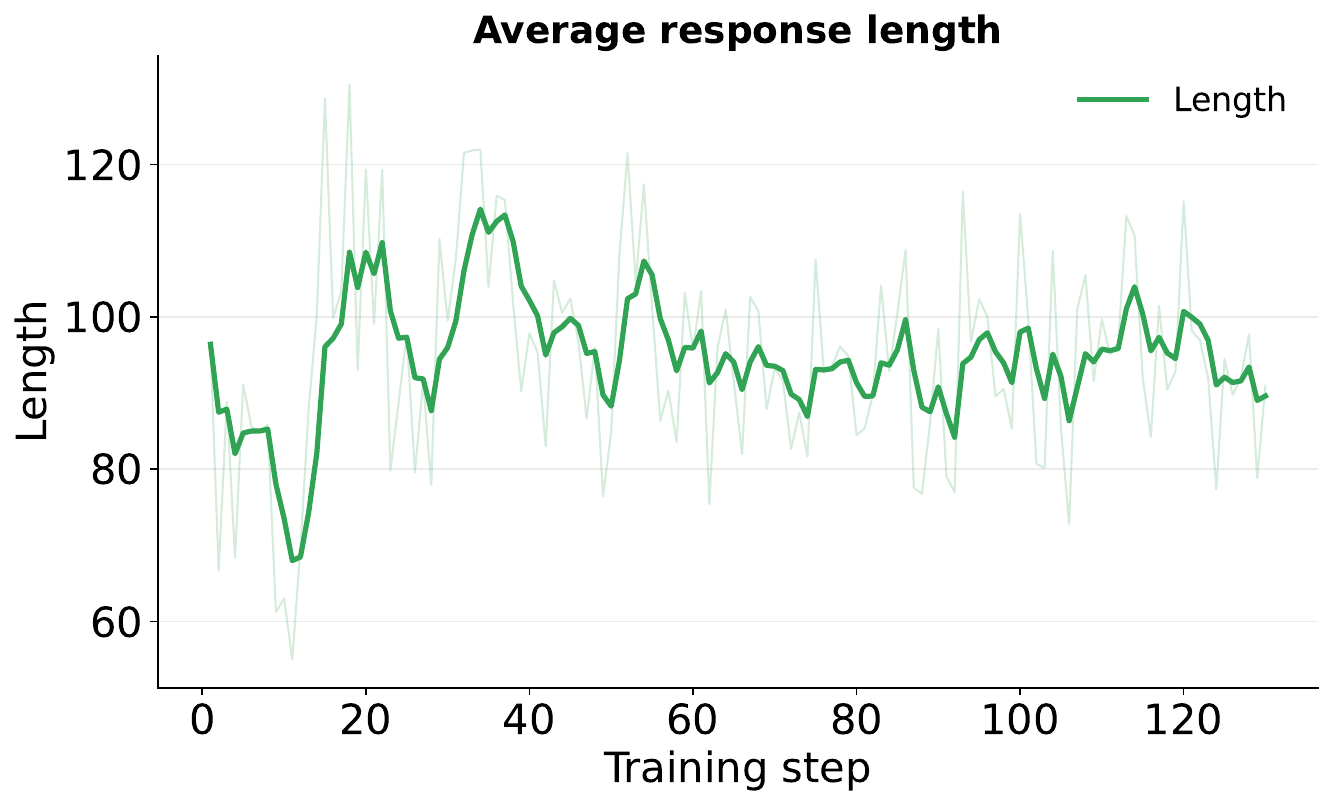}
    \caption{}
    \label{fig:suppl-response-length}
  \end{subfigure}
  \caption{Training dynamics. (a) Adaptive weight during training. (b) Rollout accuracy during training. (c) Average response length.}
  \label{fig:suppl-training-dynamics}
\end{figure}

\begin{table}[h!]
  \centering
  \small
  \setlength{\tabcolsep}{4pt}
  \renewcommand{\arraystretch}{1.0}
  \begin{tabularx}{\linewidth}{@{}>{\raggedright\arraybackslash}p{0.2\linewidth}>{\raggedright\arraybackslash}X@{}}
    \toprule
    \multicolumn{2}{@{}c@{}}{\begin{minipage}[t]{\columnwidth}
        \centering
        \includegraphics[width=0.9\linewidth]{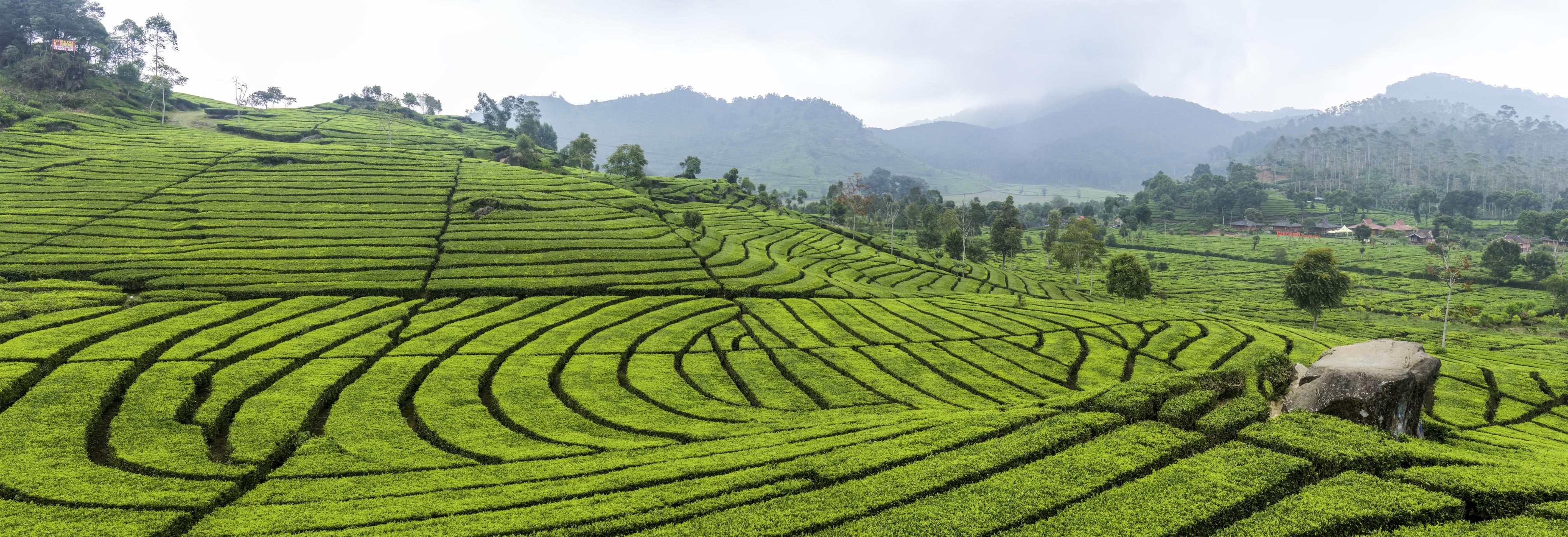}
        \par\vspace{2mm}
      \end{minipage}}\\
    \textbf{User}
    & Where are the houses located relative to the tea fields? Select from the following choices. \newline 
    (A) In the bottom center \newline (B) In the middle of the tea fields \newline (C) At the top right corner \newline (D) At the top left corner\\
    \midrule
    \textbf{OPD-V-4B}
    & The houses are located in the middle of the tea fields, as seen in the image — they are nestled among the green tea plantations, not at the corners or bottom center.
    \newline
      \textbf{Correct answer: \textcolor{red}{(B) In the middle of the tea fields}}\\
    \midrule
    \textbf{RAVO-4B (Ours)}
    & Looking at the image, we can see a large expanse of green tea fields covering most of the landscape. In the background, toward the right side of the image, there is a cluster of houses with red roofs and some structures that appear to be part of a village or settlement. These are situated on the edge of the tea fields, not in the middle, bottom center, or top left. The houses are clearly visible in the upper right portion of the image, nestled among trees and adjacent to the tea fields.
    \newline
      \textbf{Correct answer: \textcolor{ravogreen}{(C) At the top right corner}}\\
    \bottomrule
  \end{tabularx}
  \caption{\method identifies the spatial relationship between the houses and tea fields.}
  \label{tab:suppl-case-study}
\end{table}

\begin{table}[h!]
  \centering
  \small
  \setlength{\tabcolsep}{4pt}
  \renewcommand{\arraystretch}{1.0}
  \begin{tabularx}{\linewidth}{@{}>{\raggedright\arraybackslash}p{0.2\linewidth}>{\raggedright\arraybackslash}X@{}}
    \toprule
    \multicolumn{2}{@{}c@{}}{\begin{minipage}[t]{\columnwidth}
        \centering
        \includegraphics[width=0.8\linewidth]{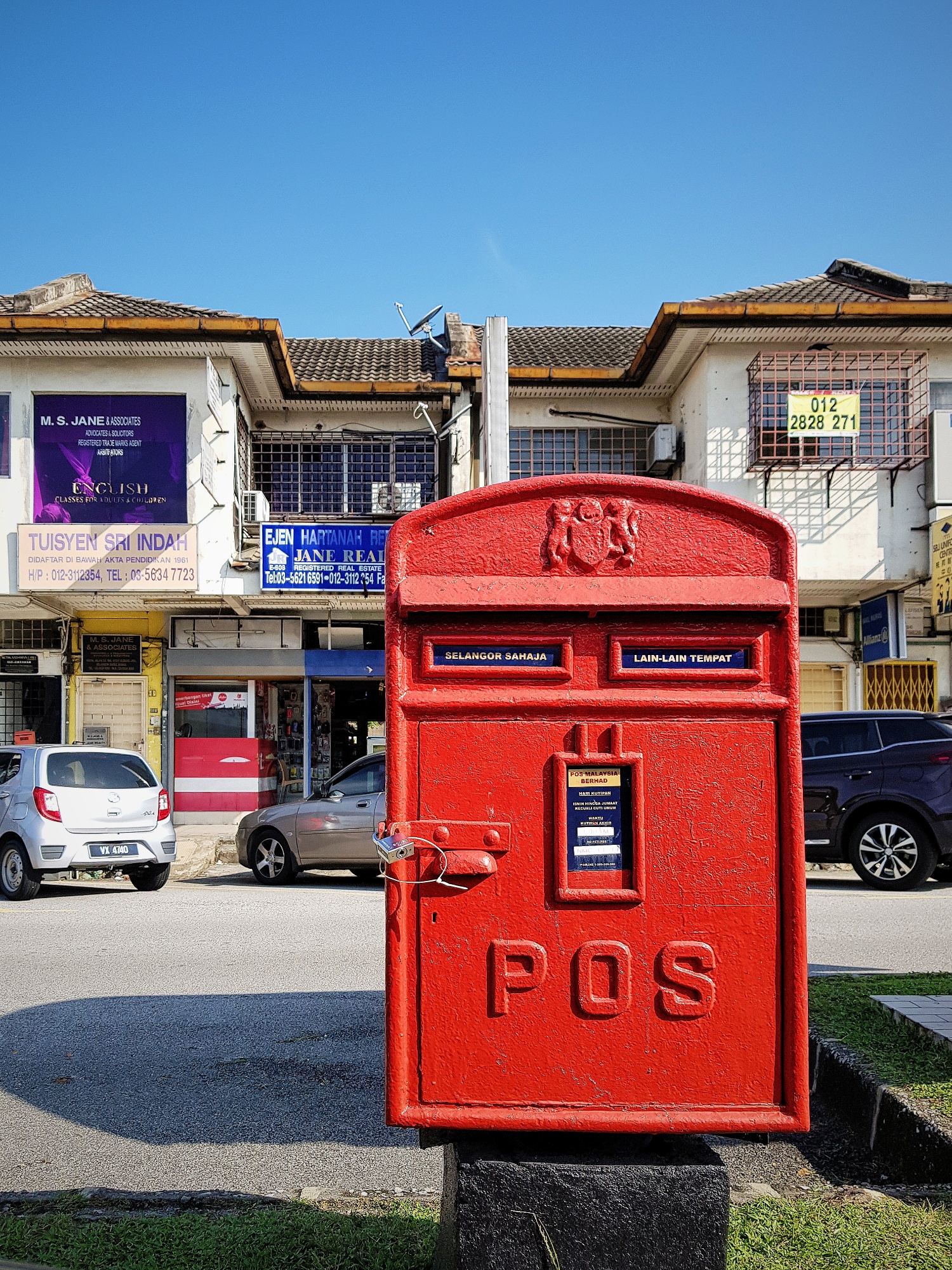}
        \par\vspace{2mm}
      \end{minipage}}\\
    \textbf{User}
    & What is the color of the lock? \newline 
    (A) yellow \quad(B) silver \quad(C) golden \quad(D) red
    \newline Answer with the option's letter from the given choices directly.\\
    \midrule
    \textbf{OPD-V-4B}
    & The lock in the image is primarily red, with some silver or metallic components (like the shackle and body), but the dominant color of the lock itself is red.
    \newline
      \textbf{Correct answer: \textcolor{red}{(D) red}}\\
    \midrule
    \textbf{RAVO-4B (Ours)}
    & The lock in the image has a metallic appearance with a shiny, reflective surface that resembles silver. While it may have some golden or reddish tones due to lighting or wear, its primary color is best described as silver.
    \newline
      \textbf{Correct answer: \textcolor{ravogreen}{(B) silver}}\\
    \bottomrule
  \end{tabularx}
  \caption{\method recognizes the lock's silver color.}
  \label{tab:suppl-case-color}
\end{table}

\paragraph{Adaptive supervision weights.}
\Cref{fig:suppl-adaptive-weights} shows that the raw distillation weight increases during training, whereas the raw student-RLVR weight generally decreases. The increasing distillation weight reflects improving positive-teacher accuracy. The student-RLVR weight $w_{R,x}=4s_x(1-s_x)$ peaks at $s_x=0.5$ and decreases as accuracy rises beyond this point. Its downward trend is consistent with student accuracy increasing toward approximately 70\% in \cref{fig:suppl-rollout-accuracy}, while the weighting continues to emphasize rollout groups containing both correct and incorrect responses. After separate mini-batch normalization, the weights adjust the relative contributions of queries within each objective while preserving its overall weight scale.

\paragraph{Independent rollout accuracy.}
\Cref{fig:suppl-rollout-accuracy} shows improving accuracy under all three visual conditions. The positive teacher consistently achieves the highest accuracy, with its smoothed curve rising from approximately 0.70 to 0.81, while student accuracy increases from approximately 0.40 to 0.70. The student initially performs below the negative teacher but later surpasses it, so its aggregate accuracy eventually falls between those of the two teachers. The positive teacher's sustained advantage indicates the value of privileged regional evidence throughout training, while the changing student--negative-teacher relationship illustrates why guidance reliability should be assessed online using all three behavioral signals.

\paragraph{Response length.}
\Cref{fig:suppl-response-length} shows fluctuations in average response length without sustained growth over training. The smoothed curve remains mostly between roughly 80 and 110 tokens and ends at a length comparable to its initial value. Together with the improving rollout accuracy in \cref{fig:suppl-rollout-accuracy}, this shows that training yields more accurate answers while maintaining broadly stable generation length.

\section{Case Study}
\label{sec:suppl-cases}

\Cref{tab:suppl-case-study} illustrates spatial relationship recognition. \method correctly locates the houses at the upper-right edge of the tea fields, whereas OPD-V places them in the middle of the fields. \Cref{tab:suppl-case-color} illustrates local attribute recognition. \method identifies the lock's primary color as silver, whereas OPD-V incorrectly describes it as red.

\end{document}